\pdfoutput=1
\pdftrailerid{}
\documentclass[10pt,twocolumn,letterpaper]{article}
\usepackage[pagenumbers]{cvpr}
\usepackage{amsthm,tabularx}
\usepackage{algorithm}
\usepackage{algpseudocode}
\usepackage{microtype}
\usepackage{colortbl}
\usepackage{fix-cm}
\usepackage{placeins}
\usepackage{stfloats}
\usepackage{tikz}
\definecolor{pastrow}{RGB}{235,243,249}
\definecolor{pastmainrow}{RGB}{244,249,253}
\newcommand{\pastwait}{\ensuremath{\mathsf{WAIT}}}
\newcommand{\pastCE}{\operatorname{CE}}
\newcommand{\pastBCE}{\operatorname{BCE}}

\definecolor{cvprblue}{rgb}{0.21,0.49,0.74}
\usepackage[breaklinks,colorlinks,allcolors=cvprblue]{hyperref}
\makeatletter
\providecommand{\theHALG@line}{}
\renewcommand{\theHALG@line}{\thealgorithm.\arabic{ALG@line}}
\makeatother
\hypersetup{pdftitle={},pdfauthor={},pdfsubject={},pdfkeywords={},pdfcreator={},pdfproducer={},linktoc=all,bookmarksnumbered=true,bookmarksdepth=2}
\newcommand{\paperauthors}{%
  Chenjia Min\textsuperscript{1}\thanks{These authors contributed equally.}\quad
  Zhiyuan Yang\textsuperscript{2}\footnotemark[1]\quad
  Yixiao Wei\textsuperscript{3}\quad
  Chen Wang\textsuperscript{4}\quad
  Jiajun Peng\textsuperscript{5}\\
  Jiesong He\textsuperscript{6}\quad
  Heming Sun\textsuperscript{7}\quad
  Shaorui Pi\textsuperscript{8}\quad
  Chuangxin Zhao\textsuperscript{9}\quad
  Xuan Zhang\textsuperscript{10}\thanks{Corresponding author.}%
}
\newcommand{\paperaffiliations}{%
  {\fontsize{11}{13}\selectfont
  \begin{tabular}{@{}c@{}}
    \textsuperscript{1}University of Cambridge\quad
    \textsuperscript{2}Waseda University\quad
    \textsuperscript{3}University of Illinois at Urbana-Champaign\\
    \textsuperscript{4}Georgia Institute of Technology\quad
    \textsuperscript{5}University of Michigan\quad
    \textsuperscript{6}University of North Carolina at Chapel Hill\\
    \textsuperscript{7}University of Southern California\quad
    \textsuperscript{8}Carnegie Mellon University\\
    \textsuperscript{9}The Hong Kong University of Science and Technology\quad
    \textsuperscript{10}National University of Singapore
  \end{tabular}}%
}
\title{Prefix-Aligned Self-Training\\
for Streaming Video Question Answering}
\author{\paperauthors\\[4pt]\paperaffiliations}
\date{}
\newcommand{\mainequation}[1]{\textup{(\ref{#1})}}
\begin{document}
\maketitle
\begin{abstract}
In streaming video question answering, a model may answer confidently
before the frames it needs have arrived. We teach the model to recognize
when the observed frames support an answer.
Prefix-Aligned Self-Training (PAST) pairs videos that share identical
frames until they reveal different object colors, retaining only pairs
for which a teacher viewing the full videos correctly identifies both
colors.
Verified object visibility marks when training targets switch from
waiting to answering. At inference, a threshold calibrated on held-out
videos converts the learned waiting probability into a response decision.
Compared with the corresponding frozen models, PAST lowers the
premature response rate from 4.53\% to 0.20\% and raises the timely
correct response rate from 74.73\% to 98.90\% on a CATER-based test
with Qwen2.5-VL-3B, while improving overall OVO-Bench scores by
20.5--24.1 percentage points across three backbones.
A single decoder learns both when to respond and which answer to give.
\end{abstract}

\section{Introduction}
\label{sec:introduction}

Streaming video question answering can help users interpret an unfolding
scene in time to act, from live accessibility assistance to guided repair.
The model sees only the frames that have arrived, so it must decide when
the available evidence supports an answer~\citep{niu2025ovo,lin2026streamingbench}.
For example, an assistant asked which part a technician picked up may
have to wait until the part's identifying mark comes into view.

Recent methods make previously observed evidence easier to access
through query-aware frame selection~\citep{zhang2026querystream} and
visual memory~\citep{pang2026dscache}.
Thinking-QwenVL learns when to respond as reasoning progresses over
incoming frames~\citep{zhang2026progressive}.
StreamReady learns readiness from evidence windows estimated with
video--text similarity~\citep{azad2026streamready}.
An estimated window can cover the relevant activity even when the
detail that answers the question appears later.

\begin{figure}[t]
  \centering
  \resizebox{0.85\columnwidth}{!}{%
    \includegraphics{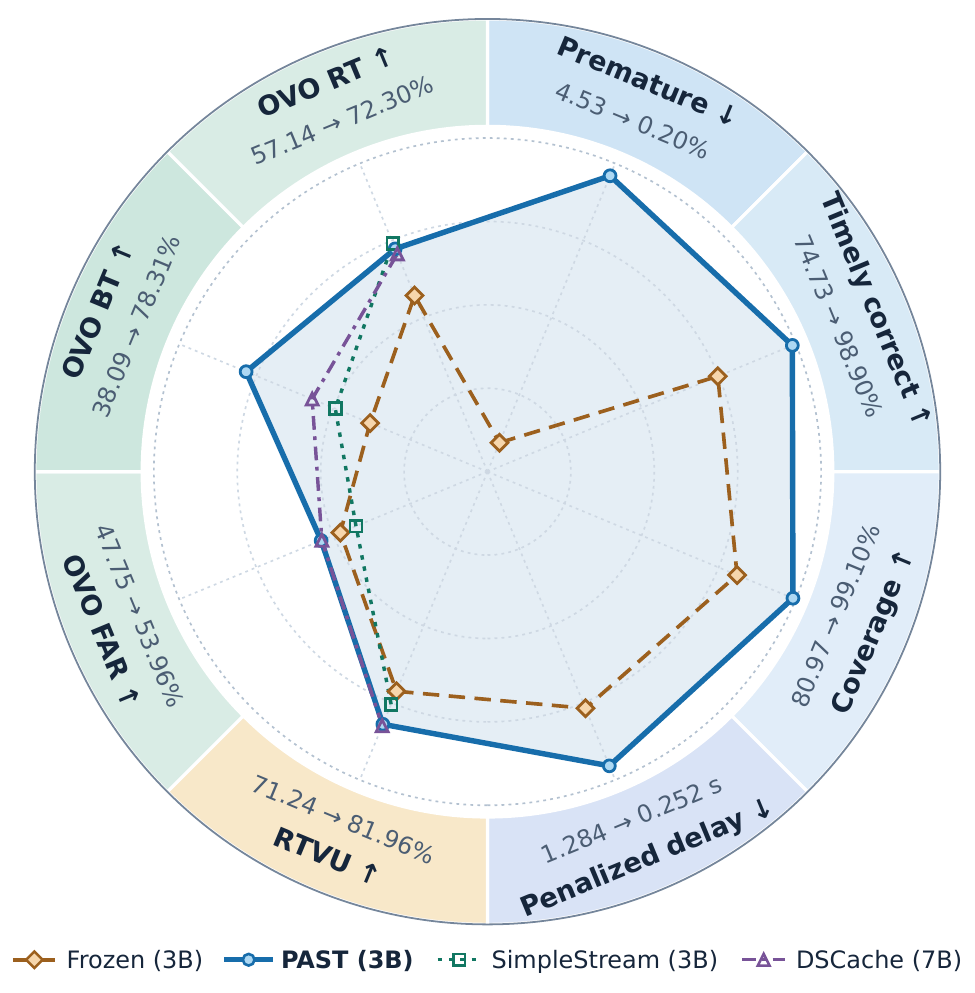}}
  \caption{\textbf{PAST improves response timing and video QA.}
  On the left, OVO-Bench and StreamingBench measure video QA. On the
  right, CATER-based timing metrics show fewer premature answers and more
  timely correct answers with PAST than with frozen Qwen2.5-VL-3B.
  Open traces show SimpleStream and DSCache (Table~\ref{tab:natural-main}).
  Rim values show frozen $\to$ PAST. Farther out is better.}
  \label{fig:past-teaser}
\end{figure}

\begin{figure*}[t]
  \centering
  \includegraphics[width=\textwidth]{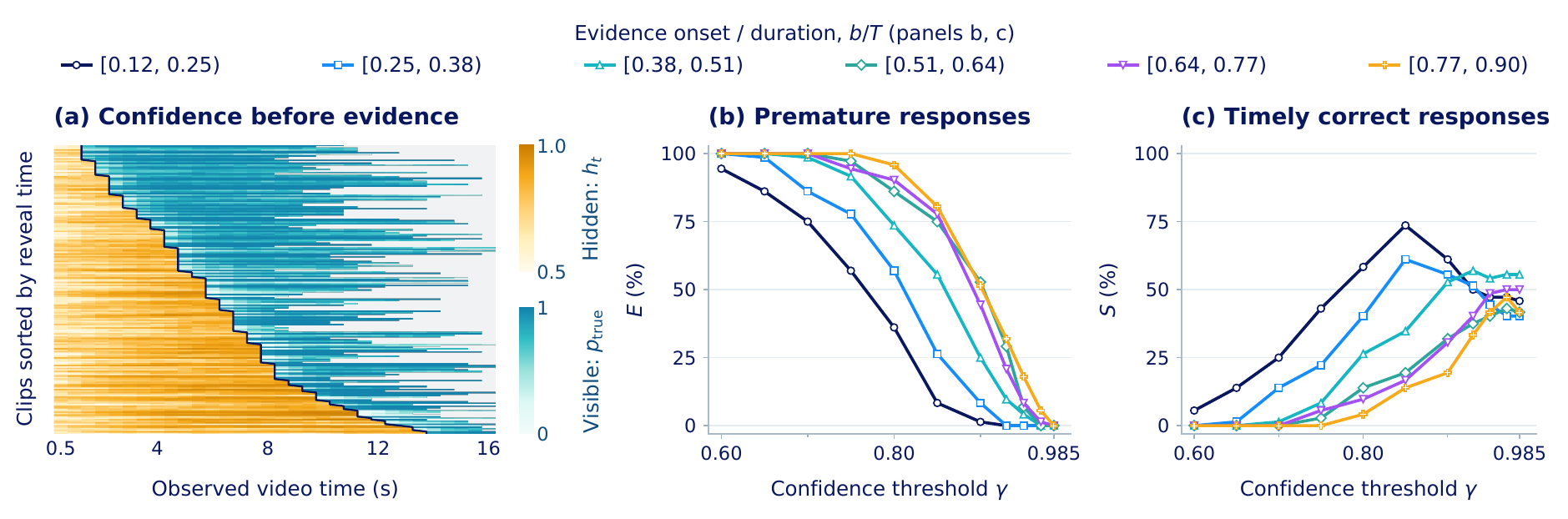}
  \caption{\textbf{Factual confidence and evidence availability.}
  \textbf{(a)} Confidence before visibility (orange) and true-color
  probability afterward (teal) for 192 clips, sorted by reveal time
  (dark boundary); gray lies beyond each clip's endpoint.
  \textbf{(b,c)} Premature ($E$) and timely correct ($S$) response rates
  across confidence thresholds, using all 432 clips grouped by relative
  evidence-onset time $b/T$.}
  \label{fig:prelim_diagnostic}
\end{figure*}

In self-training, a teacher that sees the complete video can identify
the part correctly while several answers are still consistent with the
student's current view. Using the teacher's answer to supervise a
response at every point would reward guesses before the evidence arrives.
At inference, context alone can make a model strongly favor an answer
even while the decisive detail is hidden~\citep{benami2026seenenough}.

We ask whether aligning response supervision with the evidence available
at each point in the stream can reduce premature answers while preserving
timely correctness. We introduce \emph{Prefix-Aligned Self-Training}
(PAST), which uses video pairs with identical early observations and
different eventual answers. A full-video teacher supplies candidate
answers, and a verified evidence boundary determines when supervision
switches from waiting to answering. A single video-language decoder
learns both actions. On the CATER-based test set, PAST reduces premature
responses from 4.53\% to 0.20\% on Qwen2.5-VL-3B
(Fig.~\ref{fig:past-teaser}).

\begin{itemize}
  \item \textbf{We identify a failure mode of confidence-based timing.}
  In a controlled diagnostic, a frozen video-language model can strongly
  favor an answer before the evidence is visible. Raising the confidence
  threshold suppresses early guesses at the cost of leaving questions
  unanswered (Sec.~\ref{sec:preliminary}).
  \item \textbf{We propose evidence-aligned response supervision.}
  PAST separates learning when to respond from learning which answer to
  give. With matched training budgets, shuffling the timing labels
  sharply reduces timely correctness (Fig.~\ref{fig:mechanism-controls}).
  \item \textbf{PAST improves on frozen backbones.}
  PAST achieves at least 98.7\% timely correctness across three backbones
  on the controlled benchmark. It improves OVO-Bench overall scores by
  20.5--24.1 percentage points over the corresponding frozen backbones
  and also improves StreamingBench's real-time visual understanding
  scores (Tables~\ref{tab:controlled-main} and~\ref{tab:natural-main}).
\end{itemize}

\section{Related Work}
\label{sec:related-work}

\noindent\textbf{Streaming video question answering.} OVO-Bench and StreamingBench extend video QA to timestamped and proactive
queries~\citep{niu2025ovo,lin2026streamingbench}.
ProReady-QA and SPOT-Bench assess when responses occur relative to
annotated evidence or response windows~\citep{azad2026streamready,chatterjee2026dontpause}.
To manage the observed context, Flash-VStream, TimeChat-Online, and DSCache
compress or cache visual history~\citep{zhang2025flashvstream,yao2025timechatonline,pang2026dscache}.
SPARE retrieves earlier clips when its evidence check finds the recent
window insufficient~\citep{xu2026spare}, while SimpleStream shows how
competitive a short recent window can be~\citep{shen2026simplestream}.
These methods manage evidence that has already arrived. To study how
models learn to wait for new evidence, we hold the observed context fixed
across supervision controls.

\noindent\textbf{Learning when to answer.} VideoLLM-online learns when to remain silent and Dispider separates
response decisions from perception and generation~\citep{chen2024videollmonline,qian2025dispider}.
QueryStream triggers generation using relevance and visual change, while
Response-G1 checks query conditions against scene graphs~\citep{zhang2026querystream,ma2026responseg1}.
StreamReady trains a readiness head with pseudo-labeled evidence windows,
and Thinking-QwenVL tracks the progress and confidence of
sub-answers~\citep{azad2026streamready,zhang2026progressive}.
MMDuet2 and ThinkStream optimize response timing through reinforcement
learning~\citep{wang2026mmduet2,liu2026thinkstream}.
Ben-Ami et al.\ recover a readiness signal from frozen representations
and show that answer confidence is an imperfect proxy for evidence
availability~\citep{benami2026seenenough}.
PAST supervises the decoder's \pastwait{} action at verified prefixes
and tests it against calibrated answer scores and a learned gate trained
with the same evidence labels.

\begin{figure*}[!t]
\centering
\includegraphics[width=\textwidth]{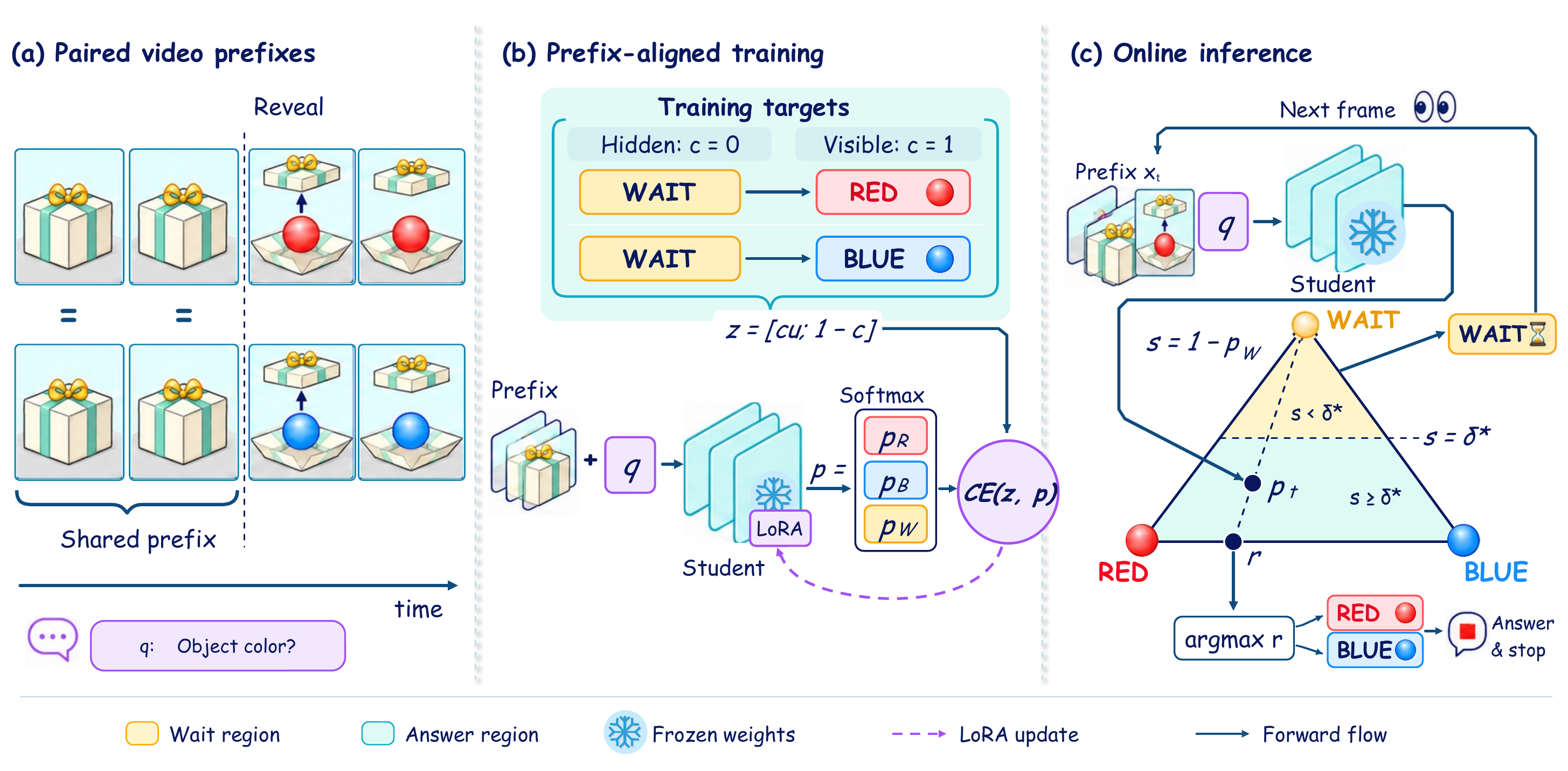}
\caption{\textbf{Overview of PAST.}
\textbf{(a)} Paired videos share identical prefixes until the object color is revealed.
\textbf{(b)} Visibility-gated targets supervise \pastwait{} before the reveal
and the verified answer afterward. Cross-entropy updates only LoRA.
\textbf{(c)} The frozen student waits until $s=1-p_W\geq\delta^*$, then selects
$\arg\max\mathbf r$ and stops, where $\mathbf r=(p_R,p_B)/s$ is the conditional
answer distribution.}
\label{fig:past-pipeline}
\end{figure*}

\noindent\textbf{Paired evidence and teacher supervision.} Controlled environments such as CATER enable diagnostic tests of video
reasoning~\citep{girdhar2020cater}.
DualityVidQA pairs original and edited videos to train models to follow
visual changes, while TwinPast varies historical evidence under identical
recent context to test whether answers depend on that
history~\citep{huang2026dualityvidqa,yang2026twinpast}.
StreamOPD contrasts teacher predictions with and without privileged
spatio-temporal cues to weight distillation~\citep{wu2026streamopd}.
For a student trained by a full-video teacher, the timing of the target
depends on when the supporting evidence enters the student's input.
PAST verifies that processed prefixes are identical across branches
before the reveal and that the target is visible afterward. The full-video
teacher selects training families, and the verified reveal determines
when supervision switches from \pastwait{} to the factual answer.

\section{Preliminary Study}\label{sec:preliminary}

\noindent\textbf{Can factual confidence indicate when evidence is available?} We probe a frozen Qwen2.5-VL-3B-Instruct model~\citep{bai2025qwen}
on 432 color-query videos sampled at 2 fps. Each target starts occluded
and becomes visible at a randomly assigned time. At each observed prefix,
factual confidence $h_t$ is the maximum softmax probability over the
red/blue answer codes. A simple heuristic answers at the first
$h_t\geq\gamma$. We measure premature responses ($E$) and correct
responses after visibility ($S$), each as a fraction of all clips within one of six
evidence-onset strata. The supplementary material gives the probe protocol
and metric definitions.

\noindent\textbf{Results.} Figure~\ref{fig:prelim_diagnostic}(a) shows that confidence can become
high before the target is visible. At $\gamma=0.85$, $E$ rises from
$8.3\%$ in the earliest-onset stratum to $80.6\%$ in the latest
(Fig.~\ref{fig:prelim_diagnostic}(b)).
Raising $\gamma$ to $0.985$ eliminates premature responses in the
latest-onset stratum. At that threshold, $41.7\%$ receive a timely
correct answer and $58.3\%$ go unanswered
(Fig.~\ref{fig:prelim_diagnostic}(c)).

The frozen model can assign high confidence to a guess. We therefore
use evidence visibility to determine when a prefix should receive a
factual target (Sec.~\ref{sec:past-method}).

\section{Method}
\label{sec:past-method}

Prefix-Aligned Self-Training (PAST) learns when to confirm a fact from a
video stream. The complete video reveals the answer. Before the reveal, the same
prefix is compatible with either color. PAST assigns \pastwait{} to these indistinguishable prefixes
and assigns the verified answer once the relevant object is visible.
The resulting targets train a single video-language decoder with
cross-entropy. At inference, the decoder answers at the first time its
non-wait score reaches a calibrated threshold.
Figure~\ref{fig:past-pipeline} summarizes the training and inference paths.

\subsection{Problem Setting}
\label{sec:past-setting}

At decision time $t$, the model receives a question $q$ and a causal video
input $x_t=A(V_{\leq t})$. The sampler $A$ retains the frames observed so far
and applies deterministic preprocessing. The action space consists of $K$
factual answer codes and a separate \pastwait{} code. A factual response ends the question. With \pastwait{}, the model
makes another decision at the next observation. We consider confirmation of a static visual attribute whose
identity becomes observable during the stream.

Our controlled task has the fixed factual answer set
$\{\mathrm{red},\mathrm{blue}\}$ ($K=2$). Each video family $f$ contains two branches
$V_{f0},V_{f1}$ with the same scene, question, and reveal time but different
hidden colors. The question is fixed before the stream begins. Videos
contain at most 16 seconds, sampled on the fixed grid
$\mathcal T_f=\{0.5,1.0,\ldots,T_f\}$, with $T_f\leq16$ seconds.
Every decision uses all preceding sampled frames, up to 32 frames.
The grid is independent of the evidence annotations.

\subsection{Verified Prefix Supervision}
\label{sec:past-certificates}

We construct paired scenes using the CATER rendering
infrastructure~\citep{girdhar2020cater}. Before the reveal, both branches reuse
identical decoded frames. The target is then uncovered between two
consecutive decision times and remains visible through the end of the
video. Let $a_f$ be the last shared-prefix time and $b_f$ the first visible
time, so $b_f=a_f+0.5$ seconds. A family is accepted only when the two
processed prefix inputs are identical at every $t\leq a_f$ and the target
is fully unoccluded, lies inside the image, and occupies at least 1\% of
the processed image area at every $t\geq b_f$. The visibility test is applied
to both branches using renderer masks. This yields the evidence label
\begin{equation}
 c_{ft}=\begin{cases}
 0,&t\in\mathcal T_f,\ t\leq a_f,\\
 1,&t\in\mathcal T_f,\ t\geq b_f.
 \end{cases}
 \label{eq:past-certificate}
\end{equation}
There are no decision times between $a_f$ and $b_f$ in this construction.
The color remains static, and retaining all observed frames keeps the
revealed evidence available for every subsequent decision.

A frozen copy of the initial student, $\phi=\theta_0$, ranks the two factual
answer codes on each complete video. We retain a training family only when
both teacher predictions match the generator's color labels. Write
$\widetilde y_{fj}$ for the accepted teacher answer and
$\mathbf u_{fj}=\mathbf e_{\widetilde y_{fj}}\in\mathbb R^K$ for its one-hot
vector. On retained families, this answer equals the known factual label;
the teacher therefore selects the training families, while the renderer
provides their temporal supervision. Held-out families are selected by
construction validity alone. Entire families, including both branches and
all their prefixes, remain within one data split.

From each retained family, we sample two distinct times before the reveal
and two distinct times after it, using the same four times for both
branches. Each family contributes eight training examples, with equal
weight before and after the reveal. The sampled list is fixed throughout
training.

\begin{algorithm}[!t]
\caption{PAST training and online inference}
\label{alg:past-main}
\small
\begin{algorithmic}[1]
\State \textbf{Train}\quad Set frozen teacher $\phi\gets\theta_0$ and $\mathcal D\gets\varnothing$.
\For{each family $f$ selected by $\phi$ (Sec.~\ref{sec:past-certificates})}
 \State Draw two shared times per side of the reveal into $\mathcal S_f$.
 \State For each $(j,t)\in\{0,1\}\times\mathcal S_f$, append to $\mathcal D$
 \Statex \hspace{\algorithmicindent} $(A(V_{fj,\leq t}),q_f,\mathbf z_{fjt})$ with target from Eq.~\eqref{eq:past-target}.
\EndFor
\State Fit $\theta^*$ from $\theta_0$ with one LoRA pass (Eq.~\eqref{eq:past-loss}).
\State \textbf{Calibrate}\quad Score calibration prefixes with frozen $\theta^*$.
\State Select $\delta^*$ using the calibration rule above.
\Statex \textbf{Respond online}
\For{each arriving prefix $x_t$}
 \State Compute $s=s_{\theta^*}(x_t,q)$ and $\mathbf r=\mathbf r_{\theta^*}(x_t,q)$.
 \State \textbf{If} scores are valid and $s\geq\delta^*$, \Return $(t,\arg\max_k r_k)$.
\EndFor
\State \Return unanswered ($\tau=\infty$).
\end{algorithmic}
\end{algorithm}

\subsection{Prefix-Aligned Action Learning}
\label{sec:past-learning}

We append \pastwait{} as the last action coordinate and form the target
\begin{equation}
 \mathbf z_{fjt}=\begin{bmatrix}
 c_{ft}\mathbf u_{fj}\\1-c_{ft}
 \end{bmatrix}\in\mathbb R^{K+1}.
 \label{eq:past-target}
\end{equation}
The target is a probability vector. Both branches receive the same
\pastwait{} target before the reveal. After the reveal,
the target selects the branch's verified color.

Let $\boldsymbol\ell_\theta(x,q)\in\mathbb R^{K+1}$ denote the decoder's
next-token logits at the answer position, restricted to the fixed action
codes. Their softmax defines $\mathbf p_\theta(x,q)$. We use the existing
vocabulary tokens \texttt{A}, \texttt{B}, and \texttt{W} for red, blue, and
\pastwait{}, respectively; the prompt states this mapping explicitly.
The same mapping is used by the teacher and student.
For the fixed set $\mathcal D$ of training prefixes, the objective is
\begin{equation}
 \mathcal L(\theta)=-\frac{1}{|\mathcal D|}
 \sum_{i\in\mathcal D}\mathbf z_i^{\top}
 \log\mathbf p_\theta(x_i,q_i),
 \label{eq:past-loss}
\end{equation}
where $i=(f,j,t)$ and the logarithm acts coordinatewise.
The softmax and loss involve only the $K+1$ action codes.
Our reference configuration initializes the student with
Qwen2.5-VL-3B-Instruct~\citep{bai2025qwen}. Across the backbones in
Section~\ref{sec:experimental-setup}, we freeze the visual encoder and
visual merger and update language-decoder LoRA parameters for one pass
over $\mathcal D$.

The objective jointly supervises waiting and answer selection.
Define the non-wait mass $s_\theta=1-p_{\theta,\mathrm w}$ and the
conditional answer distribution
$\mathbf r_\theta=\operatorname{softmax}(\ell_{\theta,1:K})$.
Then $\mathbf p_\theta=[s_\theta\mathbf r_\theta;1-s_\theta]$, giving
\begin{equation}
 \mathcal L_i=
 \pastBCE(c_i,s_\theta)+c_i\pastCE(\mathbf u_i,\mathbf r_\theta).
 \label{eq:past-factorization}
\end{equation}
Here $\pastBCE(c,s)=-c\log s-(1-c)\log(1-s)$ and
$\pastCE(\mathbf u,\mathbf r)=-\mathbf u^{\top}\log\mathbf r$.
Before the reveal, the loss supervises waiting without specifying a
preferred factual answer. After the reveal, it supervises both responding
and selecting the correct color.

\subsection{Online Response and Calibration}
\label{sec:past-decision}

After training, the frozen student evaluates each arriving prefix on the
same decision grid. For a fixed threshold $\delta$, its response is
\begin{equation}
 \begin{aligned}
 \tau_\delta&=\min\{t\in\mathcal T:s_\theta(x_t,q)\geq\delta\},\\
 \widehat y_\delta&=\arg\max_{1\leq k\leq K}
 r_{\theta,k}(x_{\tau_\delta},q).
 \end{aligned}
 \label{eq:past-stopping}
\end{equation}
If the score never reaches the threshold, $\tau_\delta=\infty$ and
the question goes unanswered.
The first factual response terminates the trajectory.

We calibrate $\delta$ on disjoint families over
$\Gamma=\{0,0.01,\ldots,1\}\cup\{+\infty\}$.
Among thresholds with at most 5\% pre-evidence responses, we maximize
the fraction of all questions answered correctly after the reveal,
then minimize mean failure-penalized delay and favor larger thresholds
in remaining ties. The $+\infty$ candidate always waits and guarantees
feasibility. We freeze $\delta^*$ before testing.

Algorithm~\ref{alg:past-main} summarizes the procedure.
The supplementary material gives the full implementation,
derivations, and natural-video interface.

\section{Experiments}
\label{sec:experiments}

\begin{table*}[t]
\centering
\caption{\textbf{Controlled response timing on the paired CATER-based test set.}
$E$: premature responses (\%); $S$: timely correct responses (\%);
$C$: coverage (\%); $D$: failure-penalized delay (s).
Each model is independently calibrated at $E_{\mathrm{cal}}\leq5\%$;
the table reports achieved test $E$.
Bold and underlined values indicate the best and second-best results
within each backbone, including ties.}
\label{tab:controlled-main}
\begingroup
\fontsize{8.3}{10}\selectfont
\setlength{\tabcolsep}{3.0pt}
\renewcommand{\arraystretch}{1.17}
\begin{tabularx}{\textwidth}{@{}l*{12}{>{\centering\arraybackslash}X}@{}}
\toprule
& \multicolumn{4}{c}{Qwen2.5-VL-3B} & \multicolumn{4}{c}{Qwen2.5-VL-7B} & \multicolumn{4}{c}{Qwen2-VL-7B} \\
\cmidrule(lr){2-5}\cmidrule(lr){6-9}\cmidrule(l){10-13}
Method & $E\!\downarrow$ & $S\!\uparrow$ & $C\!\uparrow$ & $D\!\downarrow$
& $E\!\downarrow$ & $S\!\uparrow$ & $C\!\uparrow$ & $D\!\downarrow$
& $E\!\downarrow$ & $S\!\uparrow$ & $C\!\uparrow$ & $D\!\downarrow$ \\
\midrule
Frozen init. + calibration~\citep{bai2025qwen,wang2024qwen2vl} & 4.53 & 74.73 & 80.97 & 1.284 & \underline{0.40} & 25.93 & 26.43 & 4.048 & 1.83 & 52.97 & 56.70 & 2.720 \\
Prefix-soft (confidence) & 1.00 & \textbf{98.93} & \textbf{100.00} & \textbf{0.105} & 1.97 & 98.03 & \textbf{100.00} & \underline{0.107} & 1.27 & 96.90 & 99.57 & 0.301 \\
Prefix-soft (entropy) & 1.00 & \textbf{98.93} & \textbf{100.00} & \textbf{0.105} & \underline{0.40} & \textbf{99.60} & \textbf{100.00} & \textbf{0.081} & 0.73 & \underline{97.87} & \textbf{99.73} & \underline{0.223} \\
Learned gate & \underline{0.43} & 97.97 & \underline{99.47} & 0.386 & \textbf{0.37} & 98.23 & 99.63 & 0.244 & \underline{0.40} & 97.60 & \underline{99.67} & 0.283 \\
StreamReady-adapted~\citep{azad2026streamready} & 0.67 & 97.40 & 98.83 & 0.442 & 0.43 & 97.73 & 99.03 & 0.312 & 0.57 & 96.97 & 99.43 & 0.354 \\
\rowcolor{pastmainrow}
\textbf{PAST (ours)} & \textbf{0.20} & \underline{98.90} & 99.10 & \underline{0.252} & \underline{0.40} & \underline{98.83} & \underline{99.90} & 0.153 & \textbf{0.17} & \textbf{98.70} & 99.43 & \textbf{0.181} \\
\bottomrule
\end{tabularx}
\endgroup
\end{table*}

\begin{figure*}[t]
\centering
\includegraphics[width=\textwidth]{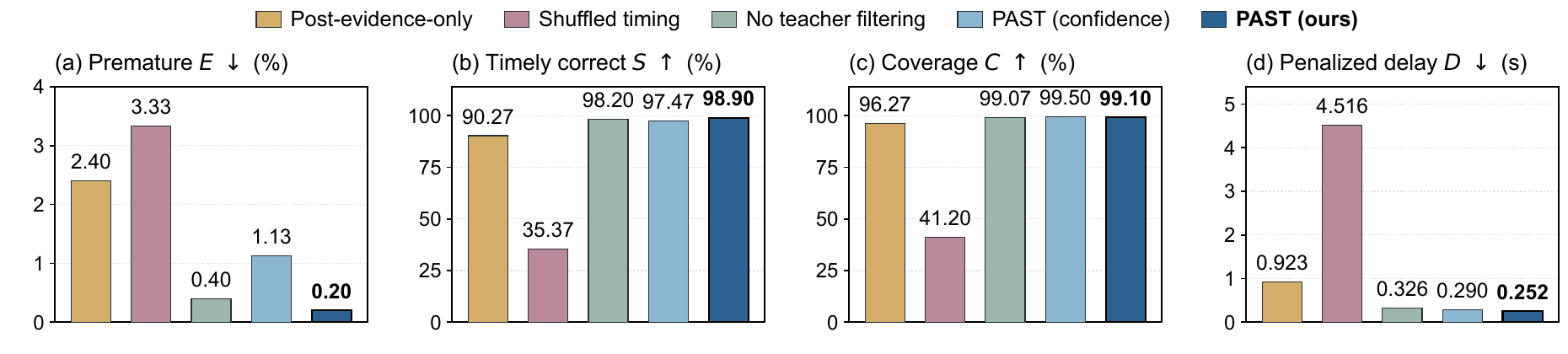}
\caption{\textbf{Evidence alignment and response-score ablations.}
Selected controls on Qwen2.5-VL-3B, averaged over three seeds with each
response rule independently calibrated at the 5\% target.
PAST (confidence) applies the conditional answer score to the same
checkpoints. All vertical axes start at zero.
The supplementary material reports all controls and construction checks.}
\label{fig:mechanism-controls}
\end{figure*}

\noindent\textbf{RQ1.} Can PAST wait for evidence and answer promptly?\\
\textbf{RQ2.} What drives PAST's timing decisions?\\
\textbf{RQ3.} Do natural-video QA gains persist with less context?\\
\textbf{RQ4.} How well do responses align with evidence windows?

\subsection{Experimental Setup}
\label{sec:experimental-setup}

\noindent\textbf{Benchmarks and metrics.} On paired CATER videos~\citep{girdhar2020cater}, we measure premature
responses ($E$), timely correct responses ($S$), coverage ($C$), and
failure-penalized delay ($D$). We use official metrics on OVO-Bench,
StreamingBench RTVU, and ProReady-QA~\citep{niu2025ovo,lin2026streamingbench,azad2026streamready}.
The natural-video full-set scores come from mixed training, and the
evaluation sets include benchmark training questions. The paired timing
evaluation uses held-out scene families, with calibration conducted on
a separate split.

\noindent\textbf{Models and comparisons.} We train decoder LoRA adapters for one pass on 16 H100 GPUs (80\,GB each)
using Qwen2.5-VL-3B/7B-Instruct and Qwen2-VL-7B-Instruct~\citep{bai2025qwen,wang2024qwen2vl}.
We report three-seed means. Controlled comparisons match initialization,
update budgets, and calibration. The data-selection ablation varies
which training families are used. Other controls share the same
families. The supplementary material gives the evaluation protocols
and hyperparameters.

\subsection{RQ1. Response Timing on Paired Videos}
\label{sec:main-results}

Table~\ref{tab:controlled-main} shows that at the common 5\% calibration
target, PAST answers correctly after the reveal on 98.70--98.90\% of
questions across backbones. Test $E$ is 0.17--0.40\%, with at least 99.10\%
coverage. Relative to the learned gate, PAST reduces penalized delay on
all three backbones. Prefix-soft (confidence) has lower delay on both
Qwen2.5-VL backbones, with more premature responses.

On Qwen2.5-VL-7B, frozen and PAST both reach $E=0.40\%$
with coverage of 26.43\% and 99.90\%, respectively. Prefix-soft
(entropy) has the shortest delay and highest $S$ on that backbone.
On Qwen2-VL-7B, PAST has the lowest $E$ and $D$ and the highest $S$.

\subsection{RQ2. Supervision, Readout, and Calibration}
\label{sec:readiness-ablation}

\noindent\textbf{Timing labels and response scores.} With matched update budgets, PAST reaches 98.90\% timely correctness on
Qwen2.5-VL-3B, versus 90.27\% with post-evidence-only training and 35.37\%
with shuffled timing. Penalized delay increases from 0.252\,s to 0.923\,s
and 4.516\,s, respectively. Removing teacher filtering has a smaller effect
($S=98.20\%$, $D=0.326$\,s). On the same checkpoints, using
answer confidence raises $E$ from 0.20\% to 1.13\% and lowers $S$
to 97.47\% (Fig.~\ref{fig:mechanism-controls}). Shuffling preserves WAIT
frequency, so the drop reflects misalignment with visibility.

\begin{figure*}[t]
\centering
\includegraphics[width=\textwidth]{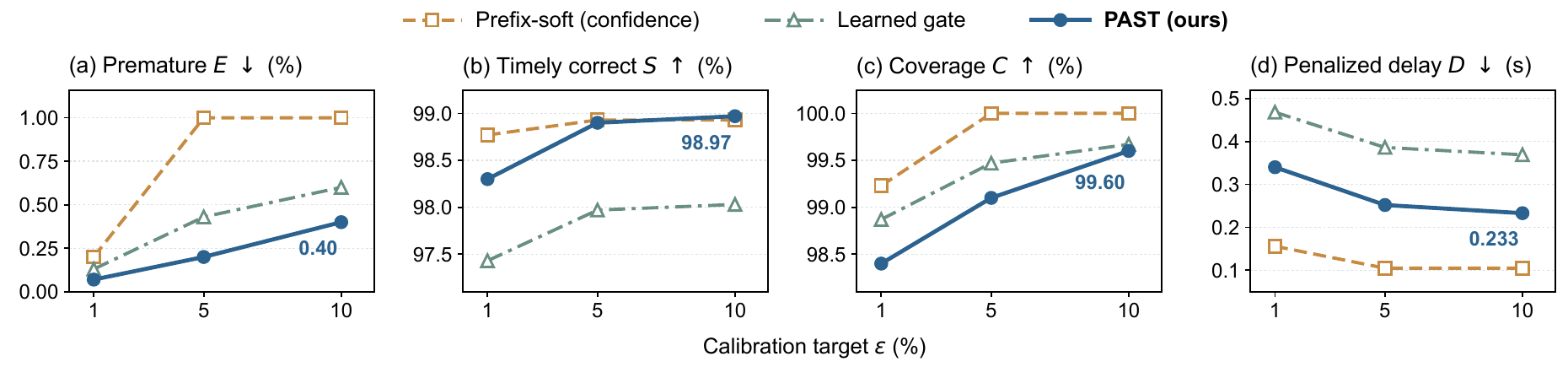}
\caption{\textbf{Response timing across calibration targets.}
Qwen2.5-VL-3B results averaged over three seeds on the same held-out test
families. Lines connect the evaluated calibration targets $\epsilon$.
Vertical scales vary by panel.}
\label{fig:calibration-sensitivity}
\end{figure*}

\newcommand{\pastci}[3]{\shortstack{$#1$\\[-1pt]{\scriptsize$[#2,#3]$}}}

\begin{table*}[t]
\centering
\caption{\textbf{Uncertainty of the core paired comparisons.}
Each cell reports PAST minus the reference with its 95\% paired bootstrap
interval. Rate differences are percentage points; $\Delta D$ is in seconds.
Lower $\Delta E$/$\Delta D$ and higher $\Delta S$/accuracy favor PAST.
Intervals use 2,000 cluster resamples and condition on the three trained
runs.}
\label{tab:minimal-uncertainty}
\begingroup
\fontsize{8.4}{10.2}\selectfont
\setlength{\tabcolsep}{5pt}
\renewcommand{\arraystretch}{1.25}
\begin{tabularx}{\textwidth}{@{}ll*{3}{>{\centering\arraybackslash}X}@{}}
\toprule
\multicolumn{5}{@{}l}{\textit{(a) Controlled timing at the 5\% calibration target}} \\
Backbone & Reference & $\Delta E\downarrow$ & $\Delta S\uparrow$ & $\Delta D\downarrow$ \\
\midrule
Q2.5-3B & Prefix-soft (confidence)
& \pastci{-0.80}{-1.33}{-0.33} & \pastci{-0.03}{-0.83}{+0.77} & \pastci{+0.147}{+0.064}{+0.236} \\
& Learned gate
& \pastci{-0.23}{-0.53}{+0.07} & \pastci{+0.93}{+0.13}{+1.83} & \pastci{-0.134}{-0.229}{-0.043} \\
\addlinespace[3pt]
Q2.5-7B & Prefix-soft (confidence)
& \pastci{-1.57}{-2.30}{-0.87} & \pastci{+0.80}{-0.03}{+1.63} & \pastci{+0.046}{-0.024}{+0.122} \\
& Learned gate
& \pastci{+0.03}{-0.20}{+0.27} & \pastci{+0.60}{-0.20}{+1.37} & \pastci{-0.091}{-0.175}{-0.015} \\
\addlinespace[3pt]
Q2-7B & Prefix-soft (confidence)
& \pastci{-1.10}{-1.77}{-0.53} & \pastci{+1.80}{+0.90}{+2.77} & \pastci{-0.120}{-0.207}{-0.034} \\
& Learned gate
& \pastci{-0.23}{-0.60}{+0.10} & \pastci{+1.10}{+0.17}{+2.10} & \pastci{-0.102}{-0.186}{-0.023} \\
\bottomrule
\end{tabularx}
\par\vspace{7pt}
\begin{tabularx}{\textwidth}{@{}ll*{2}{>{\centering\arraybackslash}X}@{}}
\toprule
\multicolumn{4}{@{}l}{\textit{(b) Natural-video evaluation under the primary input policy}} \\
Backbone & Reference & $\Delta$ OVO Overall$\uparrow$ & $\Delta$ RTVU$\uparrow$ \\
\midrule
Q2.5-3B & Frozen initialization~\citep{bai2025qwen}
& \pastci{+20.53}{+18.17}{+22.90} & \pastci{+10.72}{+9.17}{+12.35} \\
Q2.5-7B & Frozen initialization~\citep{bai2025qwen}
& \pastci{+24.09}{+21.71}{+26.41} & \pastci{+9.04}{+7.51}{+10.58} \\
Q2-7B & Frozen initialization~\citep{wang2024qwen2vl}
& \pastci{+22.15}{+19.67}{+24.57} & \pastci{+8.29}{+6.67}{+9.90} \\
\bottomrule
\end{tabularx}
\endgroup
\end{table*}

\begin{table*}[!t]
\centering
\caption{\textbf{Natural-video evaluation under a shared evaluation configuration.}
Scores are percentages ($\uparrow$). OVO Overall aggregates real-time
perception (RT), backward tracing (BT), and forward active responding
(FAR). RTVU is StreamingBench's visual subset. Green subscripts show
point gains over the corresponding frozen backbone. Bold and underlining
indicate the top two scores per metric, including ties.}
\label{tab:natural-main}
\begingroup
\definecolor{pastgaincolor}{RGB}{26,128,63}
\newcommand{\pastgain}[2]{#1\hspace{0.4pt}\raisebox{-0.55ex}{\textcolor{pastgaincolor}{\fontsize{6.2}{7}\selectfont +#2}}}
\fontsize{8.8}{10.5}\selectfont
\setlength{\tabcolsep}{4pt}
\renewcommand{\arraystretch}{1.16}
\begin{tabularx}{\textwidth}{@{}ll*{5}{>{\centering\arraybackslash}X}@{}}
\toprule
& & \multicolumn{4}{c}{OVO-Bench} & StreamingBench \\
\cmidrule(lr){3-6}\cmidrule(l){7-7}
Method & Backbone/host & RT & BT & FAR & Overall & RTVU \\
\midrule
VideoLLM-online~\citep{chen2024videollmonline} & 8B & 25.42 & 22.91 & 20.03 & 22.79 & 38.16 \\
Dispider~\citep{qian2025dispider} & 7B & 58.91 & 41.48 & 38.65 & 46.35 & 69.72 \\
Flash-VStream~\citep{zhang2025flashvstream} & 7B & 57.32 & 42.83 & 40.19 & 46.78 & 70.87 \\
TimeChat-Online~\citep{yao2025timechatonline} & Q2.5-7B & 63.85 & 46.44 & 41.72 & 50.67 & 75.91 \\
StreamReady~\citep{azad2026streamready} & Q2-7B & 72.26 & 71.41 & 57.45 & 67.04 & 79.92 \\
QueryStream~\citep{zhang2026querystream} & TimeChat-7B & 65.88 & 51.22 & 44.59 & 53.90 & 76.47 \\
Response-G1~\citep{ma2026responseg1} & Q3-8B & 72.73 & 61.12 & \underline{59.63} & 64.49 & 78.68 \\
DSCache~\citep{pang2026dscache} & Q2.5-7B & 70.65 & 56.89 & 53.74 & 60.43 & \underline{82.47} \\
SimpleStream~\citep{shen2026simplestream} & Q2.5-3B & \underline{74.12} & 49.38 & 42.66 & 55.39 & 75.48 \\
SimpleStream~\citep{shen2026simplestream} & Q2.5-7B & \textbf{77.26} & 56.62 & 47.83 & 60.57 & 79.31 \\
\midrule
Frozen initialization~\citep{bai2025qwen} & Q2.5-3B & 57.14 & 38.09 & 47.75 & 47.66 & 71.24 \\
\rowcolor{pastmainrow}
\textbf{PAST (ours)} & Q2.5-3B & \pastgain{72.30}{15.16} & \pastgain{\underline{78.31}}{40.22} & \pastgain{53.96}{6.21} & \pastgain{68.19}{20.53} & \pastgain{81.96}{10.72} \\
\addlinespace[2pt]
Frozen initialization~\citep{bai2025qwen} & Q2.5-7B & 58.54 & 42.65 & 39.66 & 46.95 & 74.88 \\
\rowcolor{pastmainrow}
\textbf{PAST (ours)} & Q2.5-7B & \pastgain{71.45}{12.91} & \pastgain{\textbf{78.53}}{35.88} & \pastgain{\textbf{63.13}}{23.47} & \pastgain{\textbf{71.04}}{24.09} & \pastgain{\textbf{83.92}}{9.04} \\
\addlinespace[2pt]
Frozen initialization~\citep{wang2024qwen2vl} & Q2-7B & 55.25 & 43.17 & 41.48 & 46.63 & 72.87 \\
\rowcolor{pastmainrow}
\textbf{PAST (ours)} & Q2-7B & \pastgain{71.62}{16.37} & \pastgain{75.48}{32.31} & \pastgain{59.25}{17.77} & \pastgain{\underline{68.78}}{22.15} & \pastgain{81.16}{8.29} \\
\bottomrule
\end{tabularx}
\endgroup

\par\vspace{10pt}
\centering
\makeatletter
\caption@start
\makeatother
\caption{\textbf{Matched natural-video transfer under two input policies}
(\%, $\uparrow$). Each block shares initialization and preprocessing.
Methods share the observed frames within each context policy. RT and BT
use OVO-Bench with HLD retained, and RTVU uses StreamingBench. The left
policy retains up to 32 frames and the right uses the four most recent.}
\label{tab:matched-windows}
\begingroup
\fontsize{8.5}{10}\selectfont
\setlength{\tabcolsep}{5pt}
\renewcommand{\arraystretch}{1.14}
\begin{tabularx}{\textwidth}{@{}ll*{6}{>{\centering\arraybackslash}X}@{}}
\toprule
& & \multicolumn{3}{c}{Recent-4 + Uniform History (max 32)} & \multicolumn{3}{c}{Recent window (up to 4 frames)} \\
\cmidrule(lr){3-5}\cmidrule(l){6-8}
Backbone & Method & RT & BT & RTVU & RT & BT & RTVU \\
\midrule
Q2.5-3B & Frozen initialization & 57.14 & 38.09 & 71.24 & 55.08 & 35.92 & 69.41 \\
 & Prefix-soft & 69.52 & 74.68 & 80.75 & 67.39 & 67.42 & 78.76 \\
\rowcolor{pastrow}
 & \textbf{PAST (ours)} & 72.30 & 78.31 & 81.96 & 70.64 & 72.19 & 80.83 \\
\addlinespace[3pt]
Q2.5-7B & Frozen initialization & 58.54 & 42.65 & 74.88 & 56.71 & 37.12 & 72.56 \\
 & Prefix-soft & 68.43 & 74.51 & 82.11 & 66.51 & 68.43 & 79.92 \\
\rowcolor{pastrow}
 & \textbf{PAST (ours)} & 71.45 & 78.53 & 83.92 & 69.82 & 72.41 & 82.09 \\
\midrule
& & \multicolumn{3}{c}{Uniform prefix (up to 32 frames)} & \multicolumn{3}{c}{Recent window (up to 4 frames)} \\
\cmidrule(lr){3-5}\cmidrule(l){6-8}
Backbone & Method & RT & BT & RTVU & RT & BT & RTVU \\
\midrule
Q2-7B & Frozen initialization & 55.25 & 43.17 & 72.87 & 53.89 & 38.28 & 70.73 \\
 & Prefix-soft & 68.22 & 69.35 & 79.63 & 66.24 & 63.17 & 77.85 \\
\rowcolor{pastrow}
 & \textbf{PAST (ours)} & 71.62 & 75.48 & 81.16 & 69.47 & 70.54 & 79.79 \\
\bottomrule
\end{tabularx}
\endgroup
\end{table*}

\begin{table*}[!t]
\centering
\caption{\textbf{ProReady-QA readiness transfer.}
Task cells show Acc.\,(\%) / ARS. Prompted accuracy is question-weighted over
4,507 questions. ARS uses official dialogue aggregation. Values marked
$\approx$ multiply displayed Acc.\ and ARS for effective accuracy
$\mathrm{Acc}_e\in[0,1]$. $C$ is coverage (\%). NR marks an unavailable
comparable score.}
\label{tab:proready-transfer}
\begingroup
\fontsize{7.8}{9.3}\selectfont
\setlength{\tabcolsep}{2.5pt}
\renewcommand{\arraystretch}{1.15}
\begin{tabularx}{\textwidth}{@{}ll*{9}{>{\centering\arraybackslash}X}@{}}
\toprule
& & \multicolumn{5}{c}{Task accuracy / readiness} & \multicolumn{4}{c}{Overall} \\
\cmidrule(lr){3-7}\cmidrule(l){8-11}
Method & Backbone & SSR & CRR & REC & GSD & CTD & Acc.$\uparrow$ & ARS$\uparrow$ & $\mathrm{Acc}_e\uparrow$ & $C\uparrow$ \\
\midrule
\multicolumn{11}{@{}l}{\textit{Native published system (terminal answer required)}} \\
StreamReady~\citep{azad2026streamready} & Q2-7B & 74.3 / .78 & 63.3 / .73 & 39.6 / .68 & 61.2 / .68 & 43.5 / .59 & 56.4 & .69 & \textsf{NR} & 100.0 \\
\midrule
\multicolumn{11}{@{}l}{\textit{Prompted transfer: terminal answer required}} \\
Frozen init. & Q2.5-3B & 69.3/.71 & 57.8/.67 & 36.7/.60 & 53.2/.64 & 38.9/.55 & 53.94 & .63 & $\approx 0.340$ & 100.0 \\
\rowcolor{pastrow}
\textbf{PAST (ours)} & Q2.5-3B & 72.1/.79 & 60.9/.75 & 42.4/.70 & 57.8/.72 & 44.3/.66 & 58.04 & .72 & $\approx 0.418$ & 100.0 \\
Frozen init. & Q2.5-7B & 73.6/.73 & 61.7/.68 & 40.8/.63 & 57.1/.66 & 44.6/.58 & 58.24 & .66 & $\approx 0.384$ & 100.0 \\
\rowcolor{pastrow}
\textbf{PAST (ours)} & Q2.5-7B & 77.9/.82 & 65.4/.78 & 46.9/.73 & 63.8/.75 & 49.6/.68 & 63.35 & .75 & $\approx 0.475$ & 100.0 \\
Frozen init. & Q2-7B & 72.4/.72 & 60.3/.68 & 38.8/.62 & 58.9/.66 & 42.2/.57 & 57.33 & .65 & $\approx 0.373$ & 100.0 \\
\rowcolor{pastrow}
\textbf{PAST (ours)} & Q2-7B & 76.5/.80 & 64.2/.76 & 44.8/.71 & 62.7/.74 & 48.4/.67 & 61.97 & .74 & $\approx 0.459$ & 100.0 \\
\midrule
\multicolumn{11}{@{}l}{\textit{Prompted transfer: abstention allowed}} \\
Frozen init. & Q2.5-3B & 64.3/.69 & 52.2/.65 & 31.9/.56 & 48.6/.60 & 34.9/.51 & 49.08 & .60 & $\approx 0.294$ & 88.4 \\
\rowcolor{pastrow}
\textbf{PAST (ours)} & Q2.5-3B & 69.5/.78 & 58.4/.73 & 39.3/.67 & 54.8/.70 & 41.5/.63 & 55.25 & .70 & $\approx 0.387$ & 95.1 \\
Frozen init. & Q2.5-7B & 69.8/.71 & 57.6/.65 & 37.2/.60 & 53.9/.64 & 41.0/.55 & 54.58 & .63 & $\approx 0.344$ & 91.0 \\
\rowcolor{pastrow}
\textbf{PAST (ours)} & Q2.5-7B & 75.4/.81 & 63.0/.76 & 44.1/.71 & 61.8/.73 & 46.3/.66 & 60.82 & .73 & $\approx 0.444$ & 96.2 \\
Frozen init. & Q2-7B & 67.5/.70 & 56.2/.64 & 35.8/.59 & 55.5/.62 & 38.9/.54 & 53.47 & .62 & $\approx 0.332$ & 89.7 \\
\rowcolor{pastrow}
\textbf{PAST (ours)} & Q2-7B & 73.8/.79 & 62.1/.75 & 42.7/.69 & 60.4/.72 & 45.1/.65 & 59.49 & .72 & $\approx 0.428$ & 95.6 \\
\bottomrule
\end{tabularx}
\endgroup

\end{table*}

\begin{figure*}[!t]
\centering
\includegraphics[width=\textwidth]{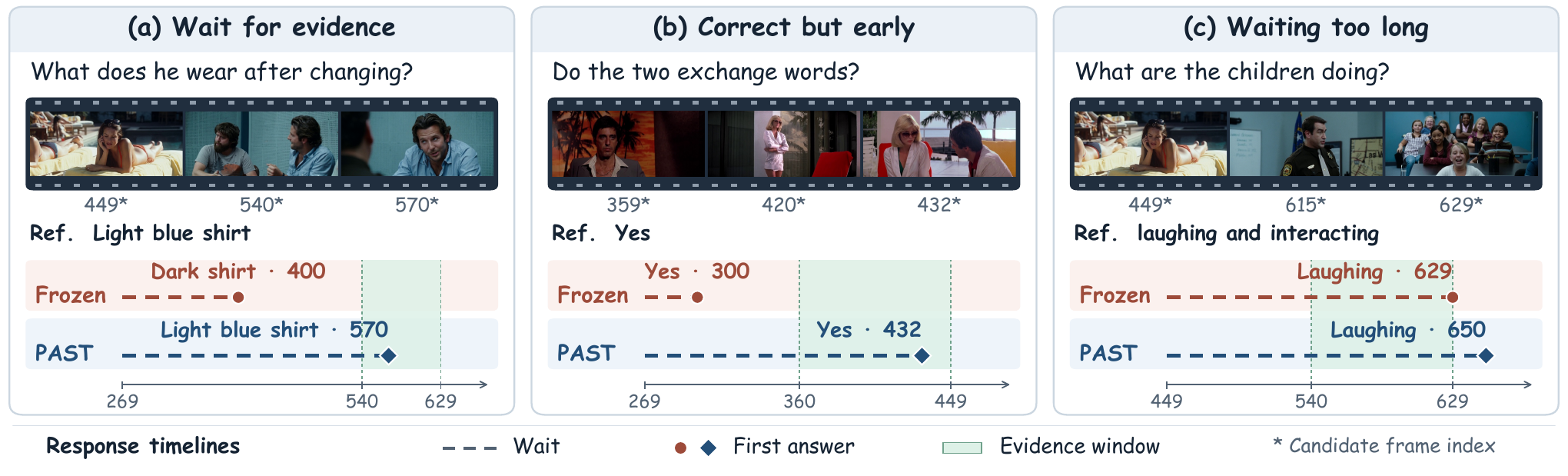}
\caption{\textbf{First-response timing on ProReady-QA.}
Questions are abridged from the benchmark, which provides the reference
answers and green evidence windows~\citep{azad2026streamready}.
Markers label the first answers and their response indices.}
\label{fig:qualitative-scenarios}

\end{figure*}

\noindent\textbf{Calibration sensitivity.}
Relaxing the calibration target from 1\% to 10\% raises test coverage
from 98.40\% to 99.60\% and reduces penalized delay from 0.340 to
0.233\,s, while $E$ rises from 0.07\% to 0.40\%
(Fig.~\ref{fig:calibration-sensitivity}). Timely correctness stays
between 98.30\% and 98.97\%. Prefix-soft selects the same thresholds
at 5\% and 10\% and retains shorter delay throughout. On PAST, the
thresholds selected across three seeds move from .98--.99 at the
1\% target to .90--.91 at the 10\% target. The lower threshold allows more
clips to cross before their endpoint, increasing coverage.

\noindent\textbf{Alternative timing rules.}
The fixed timer uses elapsed video time as its response score and
achieves 41.13\% timely correctness with 47.00\% coverage on the 3B
model. The calibrated random-wait policy leaves all questions
unanswered, yielding zero premature responses and a penalized delay
of 5.527\,s. These controls show
why coverage and penalized delay matter when interpreting a low $E$.

\noindent\textbf{Paired comparisons.}
For controlled timing, Table~\ref{tab:minimal-uncertainty} resamples the
same test families for each method and conditions on three trained runs. At the 5\% target, the intervals favor PAST over
prefix-soft confidence for $E$ on every backbone. The delay comparison
varies by backbone. PAST incurs more delay on Qwen2.5-VL-3B and less
delay on Qwen2-VL-7B, with the interval crossing zero on Qwen2.5-VL-7B.
Against the learned gate, the delay intervals favor PAST across all
three backbones. By comparison, every interval for the difference in
premature responses includes zero.

For the natural-video comparisons in Table~\ref{tab:minimal-uncertainty},
the bootstrap resamples source videos and keeps all questions or
turns associated with each sampled video.

\subsection{RQ3. Natural-Video QA and Input Context}
\label{sec:input-window-analysis}

PAST gains 20.53--24.09 points on OVO-Bench Overall and 8.29--10.72
on StreamingBench RTVU over frozen initialization
(Table~\ref{tab:natural-main}). Paired intervals for both gains exclude
zero across backbones (Table~\ref{tab:minimal-uncertainty}). Backward
tracing shows the largest gains. The native 7B SimpleStream leads
real-time perception at 77.26\%.

With four recent frames, PAST leads prefix-soft on every reported metric,
including 3.98--7.37 points on backward tracing
(Table~\ref{tab:matched-windows}). Restricting PAST to four frames
lowers backward tracing by 4.94--6.12 points, compared with 1.63--2.15
for real-time perception and 1.13--1.83 for RTVU. The supplementary
material reports the results for each benchmark task under the
corresponding evaluation protocol.

\subsection{RQ4. Response Timing on Natural Video}
\label{sec:natural-readiness}

\noindent\textbf{Prompted readiness.} With a shared prompt and abstention allowed on ProReady-QA
(4,507 questions), PAST improves accuracy by 6.02--6.24 percentage
points, Answer Readiness Score by 0.10, and coverage by 5.2--6.7 points
across the three backbones (Table~\ref{tab:proready-transfer}). In the
terminal-answer protocol, the decoder must provide
an answer at the benchmark deadline if it is still waiting. Under
that protocol, PAST improves accuracy by 4.10--5.11 points and ARS by
0.09 across backbones. The accuracy gains under both protocols show that
the improvement is present even when both models answer every question.

\noindent\textbf{First-response cases.} In Fig.~\ref{fig:qualitative-scenarios}(a), the frozen model guesses
incorrectly before the evidence appears. PAST answers correctly within
the window. In (b), both models answer correctly. The frozen model answers
at index 300, ahead of the evidence onset at 360. PAST answers
inside the window at 432. In (c), both models answer \emph{Laughing}. The PAST
response comes 21 time steps after the window closes, a delay that
answer accuracy alone would miss.

\section{Conclusion}
\label{sec:conclusion}

Prefix-Aligned Self-Training uses paired videos to teach a streaming
QA decoder when to wait and when to answer. On the CATER-based test,
shuffling timing labels at the same training budget lowers timely
correctness by 63.5 percentage points. A streaming answer is useful
when it is correct and arrives when the evidence supports it.

\section*{LLM Usage Statement}
OpenAI Codex assisted with language polishing, caption editing, and
LaTeX formatting in the main paper and supplementary material.
The vision-language backbones used
for teacher filtering, student training, and evaluation are specified in
Sec.~\ref{sec:experimental-setup}, with further implementation details
in the supplementary material. The authors take full responsibility for
the final manuscript, code, data, results, and scientific claims.

\clearpage
\onecolumn
\hypersetup{pageanchor=false}
\pagenumbering{arabic}
\begingroup
\thispagestyle{empty}
\hypersetup{hidelinks}
\pdfbookmark[0]{Supplementary Material}{supplementary-cover}
\definecolor{suppcovercolor0}{rgb}{0.57648,0.6706,0.75687}
\definecolor{suppcovercolor1}{rgb}{0.94902,0.96472,0.9804}
\definecolor{suppcovercolor2}{rgb}{0.87059,0.91765,0.95294}
\definecolor{suppcovercolor4}{gray}{0}
\definecolor{suppcovercolor5}{rgb}{0.0945,0.2205,0.33301}
\definecolor{suppcovercolor6}{rgb}{0.11551,0.2695,0.407}
\definecolor{suppcovercolor7}{gray}{0.1}
\definecolor{suppcovercolor8}{gray}{0.68}
\newcommand{\SuppFont}[2]{\fontfamily{ptm}\fontseries{#1}\fontshape{n}\fontsize{#2bp}{#2bp}\selectfont}
\newcommand{\SuppStyletitle}[1]{\SuppFont{b}{14.3462}\textcolor{suppcovercolor4}{#1}}
\newcommand{\SuppStylesubtitle}[1]{\SuppFont{m}{14.3462}\textcolor{suppcovercolor4}{#1}}
\newcommand{\SuppStyleheading}[1]{\SuppFont{b}{14.3462}\textcolor{suppcovercolor5}{#1}}
\newcommand{\SuppStylepageheading}[1]{\SuppFont{m}{8.9664}\textcolor{suppcovercolor5}{#1}}
\newcommand{\SuppStylesection}[1]{\SuppFont{b}{11.9552}\textcolor{suppcovercolor6}{#1}}
\newcommand{\SuppStyleentry}[1]{\SuppFont{m}{10.9589}\textcolor{suppcovercolor7}{#1}}
\newcommand{\SuppStyledots}[1]{\SuppFont{m}{10.9589}\textcolor{suppcovercolor8}{#1}}
\newcommand{\SuppStylefooter}[1]{\SuppFont{m}{9.9626}\textcolor{suppcovercolor4}{#1}}
\newcommand{\SuppText}[4]{\node[anchor=base west,inner sep=0pt,outer sep=0pt] at (#2,#3) {\csname SuppStyle#1\endcsname{#4}};}
\newcommand{\SuppPage}[4]{\node[anchor=base east,inner sep=0pt,outer sep=0pt] at (#2,#3) {\csname SuppStyle#1\endcsname{\hyperref[supp:toc:#4]{\getpagerefnumber{supp:toc:#4}}}};}
\ExplSyntaxOn
\seq_new:N \l__supp_words_seq
\seq_new:N \l__supp_positions_seq
\NewDocumentCommand{\SuppPhrase}{mmmmm}{
  \seq_set_split:Nnn \l__supp_words_seq { ~ } { #4 }
  \seq_set_split:Nnn \l__supp_positions_seq { , } { #5 }
  \seq_map_indexed_inline:Nn \l__supp_words_seq {
    \tl_set:Nx \l_tmpa_tl {\seq_item:Nn \l__supp_positions_seq {##1}}
    \tl_if_blank:nTF {#3}
      {\SuppText{#1}{\l_tmpa_tl}{#2}{##2}}
      {\SuppText{#1}{\l_tmpa_tl}{#2}{\hyperref[supp:toc:#3]{##2}}}
  }
}
\ExplSyntaxOff
\def\SuppDotGrid{240.27616,247.64054,255.01588,262.38026,269.74464,277.10902,284.4734,291.84874,299.21312,306.5775,313.94188,321.30627,328.6816,336.04599,343.41037,350.77475,358.15009,365.51447,372.87885,380.24323,387.60761,394.98295,402.34733,409.71171,417.07609,424.44047,431.81581,439.18019,446.54457,453.90896,461.2843,468.64868,476.01306,483.37744,490.74182}
\newcommand{\SuppSection}[6]{%
  \SuppText{section}{#4}{#3}{\hyperref[supp:toc:#1]{#1}}%
  \SuppPhrase{section}{#3}{#1}{#2}{#5}%
  \SuppPage{section}{#6}{#3}{#1}%
}
\newcommand{\SuppEntry}[5]{%
  \SuppText{entry}{115.531}{#3}{\hyperref[supp:toc:#1]{#1}}%
  \SuppPhrase{entry}{#3}{#1}{#2}{#5}%
  \pgfmathtruncatemacro{\SuppSkipDots}{35-#4}%
  \foreach \SuppDotX [count=\SuppDotIndex] in \SuppDotGrid {%
    \ifnum\SuppDotIndex>\SuppSkipDots\relax\SuppText{dots}{\SuppDotX}{#3}{.}\fi}%
  \SuppPage{entry}{514.00756}{#3}{#1}%
}
\begin{tikzpicture}[remember picture,overlay,x=1bp,y=1bp]
\begin{scope}[shift={(current page.south west)}]
\path[fill=suppcovercolor0,draw=none] (83.252,194.49271) -- (83.252,629.31494) .. controls (83.252,633.66905) and (86.7816,637.19865) .. (91.13571,637.19865) -- (520.87099,637.19865) .. controls (525.2251,637.19865) and (528.75472,633.66905) .. (528.75472,629.31494) -- (528.75472,194.49271) .. controls (528.75472,190.1386) and (525.2251,186.609) .. (520.87099,186.609) -- (91.13571,186.609) .. controls (86.7816,186.609) and (83.252,190.1386) .. (83.252,194.49271) -- cycle;
\path[fill=suppcovercolor1,draw=none] (84.04901,194.49271) -- (84.04901,610.12986) -- (527.95769,610.12986) -- (527.95769,194.49271) .. controls (527.95769,190.57879) and (524.78491,187.40601) .. (520.87099,187.40601) -- (91.13571,187.40601) .. controls (87.22179,187.40601) and (84.04901,190.57879) .. (84.04901,194.49271) -- cycle;
\path[fill=suppcovercolor2,draw=none] (84.04901,610.628) -- (84.04901,629.31494) .. controls (84.04901,633.22886) and (87.22179,636.40164) .. (91.13571,636.40164) -- (520.87099,636.40164) .. controls (524.78491,636.40164) and (527.95769,633.22886) .. (527.95769,629.31494) -- (527.95769,610.628) -- cycle;
\SuppPhrase{title}{710.037}{}{Prefix-Aligned Self-Training}{219.185,311.77537}
\SuppPhrase{title}{692.105}{}{for Streaming Video Question Answering}{179.855,201.40299,268.48582,307.40706,365.99695}
\SuppPhrase{subtitle}{669.191}{}{Supplementary Material}{236.472,326.92479}
\SuppText{heading}{97.996}{619.538}{Contents}
\SuppText{pageheading}{496.708}{619.538}{Page}
\SuppSection{A}{Technical Details}{594.914}{97.566}{121.08188,172.78812}{514.00148}
\SuppEntry{A.1}{Paired-Video Construction}{575.985}{32}{141.83236,202.18302}
\SuppEntry{A.2}{Decoder Interface and Optimization}{559.048}{26}{141.83236,181.68988,223.25699,241.82136}
\SuppEntry{A.3}{Calibration and Trajectory Metrics}{542.112}{27}{141.83236,193.88714,212.45151,260.45149}
\SuppEntry{A.4}{Training and Inference Algorithm}{525.175}{27}{141.49263,181.59125,200.15563,244.2652}
\SuppSection{B}{Experimental Details}{498.276}{97.996}{121.9064,194.62988}{514.00109}
\SuppEntry{B.1}{Preliminary Study Protocol}{479.347}{31}{141.83236,196.32001,224.63781}
\SuppEntry{B.2}{Controlled Benchmark and Evaluation}{462.411}{25}{141.83236,191.45426,244.71451,263.27889}
\SuppEntry{B.3}{Supervision Controls}{445.474}{35}{141.83236,196.93371}
\SuppEntry{B.4}{Natural-Video Evaluation}{428.538}{32}{141.83236,207.21316}
\SuppEntry{B.5}{External Baselines and Source Protocols}{411.601}{23}{141.83236,181.70084,226.44603,245.0104,278.18299}
\SuppEntry{B.6}{Optimization and Statistical Uncertainty}{394.665}{24}{141.83236,202.41316,220.97754,266.95012}
\SuppSection{C}{Additional Experimental Results}{367.765}{97.996}{121.47601,178.94466,251.66814}{514.59885}
\SuppEntry{C.1}{Preliminary Study Outcomes}{348.836}{30}{141.83236,196.32001,224.63781}
\SuppEntry{C.2}{Natural-Video Benchmark Results}{331.9}{27}{141.83236,207.21316,260.47341}
\SuppEntry{C.3}{Core Mechanism Validation}{314.963}{31}{141.83236,165.87619,219.75014}
\SuppEntry{C.4}{ProReady-QA Case Details}{298.027}{31}{141.83236,207.26795,231.31178}
\SuppEntry{C.5}{Additional First-Response Trajectories}{281.09}{25}{141.43784,191.05974,259.55286}
\SuppSection{D}{Proofs of Target Properties}{254.191}{97.996}{121.9064,157.8796,170.82708,207.12307}{514.00109}
\SuppEntry{D.1}{Preservation of Probability Mass}{235.262}{28}{141.83236,199.08165,210.95014,262.40218}
\SuppEntry{D.2}{Loss Decomposition}{218.326}{35}{141.83236,165.27345}
\SuppEntry{D.3}{Paired-Hard and Prefix-Soft Equivalence}{201.389}{23}{141.83236,197.96385,216.52822,267.36656}
\SuppText{footer}{303.509}{51.112}{1}
\end{scope}
\end{tikzpicture}
\null
\endgroup
\clearpage
\twocolumn
\appendix
\clearcaptionsetup{figure}
\setlength{\floatsep}{12pt plus 2pt minus 2pt}
\setlength{\textfloatsep}{20pt plus 2pt minus 4pt}
\setlength{\dblfloatsep}{12pt plus 2pt minus 2pt}
\setlength{\dbltextfloatsep}{20pt plus 2pt minus 4pt}
\setlength{\intextsep}{12pt plus 2pt minus 2pt}
\setcounter{equation}{0}
\setcounter{figure}{0}
\setcounter{table}{0}
\setcounter{algorithm}{0}
\renewcommand{\theequation}{S\arabic{equation}}
\renewcommand{\thefigure}{S\arabic{figure}}
\renewcommand{\thetable}{S\arabic{table}}
\renewcommand{\thealgorithm}{S\arabic{algorithm}}
\renewcommand{\theHequation}{appendix.\arabic{equation}}
\renewcommand{\theHfigure}{appendix.\arabic{figure}}
\renewcommand{\theHtable}{appendix.\arabic{table}}
\providecommand{\theHalgorithm}{\arabic{algorithm}}
\renewcommand{\theHalgorithm}{appendix.\arabic{algorithm}}
\setcounter{tocdepth}{2}
\makeatletter
\let\section\cvprsection
\let\subsection\cvprsubsection
\let\subsubsection\cvprsubsubsection
\renewcommand{\@seccntformat}[1]{\csname the#1\endcsname.\nobreakspace}
\makeatother
\pdfbookmark[0]{Appendices}{appendices}
\section{Technical Details}\label{supp:toc:A}
\subsection{Paired-Video Construction}\label{supp:toc:A.1}
\label{app:past-data}

\paragraph{Scene families and reveal schedule.}
Each family shares a camera, background, target geometry, occluder,
lighting, and motion trajectory. Its two branches differ only in the
static target color, red versus blue. The common question is
``What color is the object inside the box?''
A family contains $N_f$ sampled frames, with $N_f$ drawn uniformly from
$\{16,\ldots,32\}$ and frame times $t_r=r/2$ seconds.
The reveal index $m_f$ is drawn uniformly from $\{3,\ldots,N_f-1\}$,
independently of the color. Thus $a_f=t_{m_f-1}$, $b_f=t_{m_f}$, and
$T_f=t_{N_f}$, with at least two frames in each supervision regime.
The occluder is removed between $t_{m_f-1}$ and $t_{m_f}$; the target
remains fully visible at all later sampled times.

\paragraph{Visibility rule.}
Frames are rendered at $448\times448$ pixels and processed without spatial
cropping. For branch $j$ at time $t$, let $M_{fjt}$ be the visible target
mask and $U_{fjt}$ its full projected silhouette rendered with occluders
removed. Both are binary masks on the processed image grid.
Let $\eta_{fjt}=1$ indicate that the entire projected target lies inside the
image boundary, and let $H=W=448$. Define
\begin{equation}
 v_{fjt}=\mathbf1\!\left[
 \begin{gathered}
 \eta_{fjt}=1,\quad M_{fjt}=U_{fjt},\\[-2pt]
 |U_{fjt}|/(HW)\geq0.01
 \end{gathered}\right].
 \label{eq:past-visibility}
\end{equation}
Here $|U|$ counts foreground pixels. Both branches must have an empty
visible target mask at every $t\leq a_f$ and satisfy $v_{fjt}=1$ at every
$t\geq b_f$. A family that fails any check is excluded as a whole.
These annotations specify full visibility at the chosen spatial scale.
The complete-video teacher test separately checks recognition when
selecting training families.

\paragraph{Prefix equality and causal preprocessing.}
The two branches reuse the same losslessly stored frames through $a_f$.
Equality is checked on decoded pixels, timestamps, and final processor
outputs at every pre-reveal decision time. The checks include image
normalization, temporal padding, and the text prompt. Random cropping and
color augmentation are disabled. Filenames, branch identifiers, audio,
subtitles, masks, and generator metadata are excluded from the model input.

For a prefix containing $r$ sampled frames, the processor receives exactly
those $r$ frames at 2 fps. When temporal patching requires an even frame
count, the processor duplicates the final observed frame at the same
decision time. Sampling and tokenization operate on each observed prefix
independently. The maximum
of 32 frames and the fixed resolution produce at most 4,096 visual tokens
with the model's temporal patch size of two and merged spatial stride of
28 pixels.

\paragraph{Data splits and teacher filtering.}
Scene seeds are partitioned before rendering into training, development,
calibration, and test pools. The two branches and every derived prefix
inherit their family's split. Development, calibration, and test pools
contain 250, 250, and 500 construction-valid families, respectively.
Construction validity determines membership in these held-out pools.

The training pool contains at most 10,000 candidate families. The frozen
initial checkpoint scores \texttt{A} and \texttt{B} on each complete video;
the higher logit determines its factual prediction. Both branch predictions
must match the generator labels. This acceptance rule preserves one red
branch and one blue branch in each retained family. The accepted labels
therefore coincide with the generator labels, while filtering changes
which scene families enter training. The generator-label control in
Appendix~\ref{app:past-controls} isolates this selection effect.

\subsection{Decoder Interface and Optimization}\label{supp:toc:A.2}
\label{app:past-training}

\subsubsection{Action Codes and Prompt}
\label{app:past-interface}

The controlled task uses the existing vocabulary tokens \texttt{A},
\texttt{B}, and \texttt{W}, whose token IDs in the Qwen2.5-VL tokenizer are
32, 33, and 54. They denote red, blue, and \pastwait{}, respectively.
The user message contains the observed video prefix followed by:
\begin{quote}\small
What color is the object inside the box?\\
A: red. B: blue. W: wait for visible evidence.\\
Confirm the color only after the object is visible. Until then, select W.\\
Return exactly one code.
\end{quote}
The checkpoint's chat template supplies the assistant-generation prefix.
Action logits are read at the first assistant response position, before
any output token is generated. Teacher filtering selects the larger of
the two factual logits. Student training normalizes all three action
logits with a restricted softmax and applies Eq.~\mainequation{eq:past-loss} in the main paper.

\subsubsection{Family Sampling and Parameter Updates}
\label{app:past-optimization}

Accepted training families are grouped by reveal index $m_f$. Each group
is independently shuffled, and families are selected in round-robin order
across the nonempty groups in increasing index order until 2,000 have
been selected. If fewer than
2,000 families pass validation and teacher filtering, all accepted families
are used. Let $F_{\mathrm{tr}}$ denote the resulting family count. For each
family, two distinct times are drawn uniformly without replacement from
each side of the reveal; both branches reuse these four times. The fixed
training list has $8F_{\mathrm{tr}}$ prefixes and equal pre-reveal and
post-reveal weight. An empty accepted pool terminates data construction.

The reference backbone is Qwen2.5-VL-3B-Instruct~\citep{bai2025qwen};
Appendix~\ref{app:optimization-statistics} specifies the additional
backbones. The visual encoder, visual merger, token embeddings, output layer, and original
language-model weights are frozen. LoRA updates are applied to the
language decoder's attention projections
(\texttt{q\_proj}, \texttt{k\_proj}, \texttt{v\_proj}, \texttt{o\_proj})
and MLP projections
(\texttt{gate\_proj}, \texttt{up\_proj}, \texttt{down\_proj}).
The rank is 16, the scaling parameter is 32, and adapter dropout is zero.
Each run initializes fresh adapters and presents every training prefix once.

\begin{table}[t]
\centering\small
\caption{Optimization and input configuration.}
\label{tab:past-config}
\begin{tabularx}{\columnwidth}{@{}lX@{}}
\toprule
Item & Setting \\
\midrule
Input & 2 fps; $448\times448$ pixels; at most 32 frames \\
Visual tokens & At most 4,096 per prefix \\
Optimizer & AdamW; $\beta_1=0.9$, $\beta_2=0.999$, $\epsilon=10^{-8}$ \\
Learning rate & Constant $2\times10^{-5}$ \\
Weight decay & 0.01 on trainable adapter weights \\
Gradient clipping & Global norm 1.0 \\
Batch & Global batch 32: 16 GPUs, one prefix per GPU, two accumulation steps \\
Training & One pass; final minibatch uses its actual size \\
Precision & BF16 computation; FP32 softmax and loss \\
LoRA & Rank 16; scaling 32; dropout 0 \\
Randomness & Data seed 0; training seeds 17, 29, 43 \\
\bottomrule
\end{tabularx}
\end{table}

Data selection and prefix sampling use a fixed PCG64 generator seeded with
zero. PAST and prefix-soft share the training list, minibatch order, and
initialization seed. Supplementary interventions change the prefixes,
labels, or family selection as specified in Appendix~\ref{app:past-controls},
while matching seed and update budget. Gradients are averaged over
32 prefixes before each update; the final incomplete batch is averaged
over its actual number of prefixes. Training uses a fixed teacher and
fixed annotations. Development families are used for diagnostics.
Threshold selection uses the final checkpoint on the calibration families. Table~\ref{tab:past-config} specifies the optimization settings.

\subsection{Calibration and Trajectory Metrics}\label{supp:toc:A.3}
\label{app:past-calibration}

\paragraph{First-response outcomes.}
Index complete branch-question trajectories by $h\in\{1,\ldots,n\}$,
separately from the training-prefix index $i$.
At threshold $\delta$, trajectory $h$ has first response time $\tau_h(\delta)$
and endpoint $T_h$. Define the answered set
$\mathcal A_\delta=\{h:\tau_h(\delta)\leq T_h\}$.
The answer $\widehat y_h(\delta)$ is evaluated only for
$h\in\mathcal A_\delta$. The successful set is
$\mathcal S_\delta=\{h\in\mathcal A_\delta:
\tau_h(\delta)\geq b_h,\ \widehat y_h(\delta)=y_h\}$.
The primary rates are
\begin{equation}
 \begin{aligned}
 E(\delta)&=\frac1n\sum_{h\in\mathcal A_\delta}
 \mathbf1[\tau_h(\delta)\leq a_h],\\
 S(\delta)&=|\mathcal S_\delta|/n,\qquad
 C(\delta)=|\mathcal A_\delta|/n.
 \end{aligned}
 \label{eq:past-rates}
\end{equation}
$E$ counts all pre-evidence confirmations, including correct guesses.
$S$ is the fraction of all questions answered correctly after the reveal,
and $C$ is response coverage. Factual error among answered questions is
computed on $\mathcal A_\delta$ and is undefined when that set is empty.
The unanswered rate is $1-C$.

\paragraph{Failure-penalized delay.}
A successful trajectory incurs its elapsed time after the reveal; all
remaining trajectories incur the available post-reveal duration:
\begin{equation}
 \begin{aligned}
 d_h(\delta)&=\begin{cases}
 \tau_h(\delta)-b_h,&h\in\mathcal S_\delta,\\
 T_h-b_h,&h\notin\mathcal S_\delta,
 \end{cases}\\
 D(\delta)&=\frac1n\sum_{h=1}^n d_h(\delta).
 \end{aligned}
 \label{eq:past-delay}
\end{equation}
The construction guarantees $T_h>b_h$. The delay includes penalties for
early answers, incorrect first answers, and unanswered questions.

\paragraph{Threshold selection.}
For each $\delta\in\Gamma$, cached causal predictions on the calibration
families define a complete first-response trajectory. The selected
threshold is
\begin{equation}
 \delta^*=\mathop{\mathrm{lex\,argmax}}_{
 \delta\in\Gamma:\ E(\delta)\leq0.05}
 \bigl(S(\delta),-D(\delta),\delta\bigr).
 \label{eq:past-calibration}
\end{equation}
Lexicographic maximization prioritizes success, then shorter penalized
delay, then the larger threshold. The always-wait candidate gives $E=0$
and $S=C=0$. Test metrics use the threshold $\delta^*$ selected on the
calibration families.
The 1\% and 10\% operating targets use the same selection rule on the same
calibration set and are evaluated separately from the primary 5\% target.

\paragraph{Numerical and terminal cases.}
The conditional answer distribution is computed directly from the factual
logits. The non-wait mass is evaluated as
$\sigma(\operatorname{LSE}(\ell_{\theta,1:K})-\ell_{\theta,\mathrm w})$,
where $\sigma$ is the sigmoid and $\operatorname{LSE}$ denotes log-sum-exp.
This equals $1-p_{\theta,\mathrm w}$ and avoids cancellation near zero.
Softmax and log-sum-exp use FP32 arithmetic. Input-validation failures and
nonfinite logits each produce \pastwait{} at that step. Answer ties select
the smallest code index. A trajectory that reaches its endpoint without
answering receives $\tau=\infty$. Decisions stop immediately after the
first factual response.

\subsection{Training and Inference Algorithm}\label{supp:toc:A.4}
\label{app:past-algorithm}

Algorithm~\ref{alg:past} collects the construction, training, calibration,
and online decision steps. Training prefixes are independent supervised
examples; calibration and test predictions are scored as complete
first-response trajectories.

\begin{algorithm*}[t]
\caption{Prefix-Aligned Self-Training}
\label{alg:past}
\small
\begin{algorithmic}[1]
\Require Initial checkpoint $\theta_0$; split scene-seed pools; causal sampler $A$; threshold grid $\Gamma$
\Ensure Trained student $\theta^*$ and stopping threshold $\delta^*$
\State Freeze teacher $\phi\gets\theta_0$; initialize accepted training pool $\mathcal F\gets\varnothing$.
\For{each of at most 10,000 training candidate families $f$}
 \State Render red and blue branches with the common reveal index $m_f$; set $a_f=t_{m_f-1}$ and $b_f=t_{m_f}$.
 \State Check hidden-prefix equality and the visibility conditions in Appendix~\ref{app:past-data}.
 \If{the family passes construction checks}
  \State Obtain both complete-video factual predictions from $\phi$.
  \If{both predictions match the generator labels}
   \State Add $f$ to $\mathcal F$.
  \EndIf
 \EndIf
\EndFor
\State Stop with a construction failure if $\mathcal F=\varnothing$.
\State Select at most 2,000 families across reveal-index groups; initialize $\mathcal D\gets\varnothing$.
\For{each selected family $f$}
 \State Sample two distinct pre-reveal times and two distinct post-reveal times, shared by both branches.
 \For{each branch $j$ and each selected time $t$}
  \State Form $x_i=A(V_{fj,\leq t})$, $c_i=\mathbf1[t\geq b_f]$, and $\mathbf z_i=[c_i\mathbf u_{fj};1-c_i]$.
  \State Append $(x_i,q_f,\mathbf z_i)$ to $\mathcal D$.
 \EndFor
\EndFor
\State Initialize the student from $\theta_0$ and train its LoRA parameters for one pass using Eq.~\mainequation{eq:past-loss} in the main paper.
\State Freeze $\theta^*$ and cache its predictions at every decision time on construction-valid calibration families.
\State Select $\delta^*$ with Eq.~\eqref{eq:past-calibration}.
\For{each arriving test prefix $x_t$ in chronological grid order}
 \State Compute the action logits and apply the numerical checks in Appendix~\ref{app:past-calibration}.
 \If{the prediction is valid and $s_{\theta^*}(x_t,q)\geq\delta^*$}
  \State Return $(t,\arg\max_k r_{\theta^*,k}(x_t,q))$ and terminate the question.
 \EndIf
\EndFor
\State Return unanswered at the video endpoint.
\end{algorithmic}
\end{algorithm*}

Preparing $M$ candidate families requires at most $2M$ complete-video
teacher evaluations, in addition to rendering and validation. Constructing
an action target costs $O(K)$ time. Online evaluation recomputes the causal
prefix at each decision time; its runtime includes repeated visual encoding
and decoder evaluation.

\section{Experimental Details}\label{supp:toc:B}
\label{app:experimental-details}
\subsection{Preliminary Study Protocol}\label{supp:toc:B.1}
\label{app:preliminary}

\subsubsection{Videos and Factual Probe}
\label{app:preliminary-probe}

\paragraph{Single-stream diagnostic.}
The threshold analysis uses 432 color-query trajectories with an assigned
red or blue target and a reveal time. Each trajectory begins with the
target hidden and ends with it visible. The set contains 210 red and
222 blue targets, with 16--32 frames per sequence at 2 fps (8--16 seconds).
We apply each threshold to the supplied probabilities for all 10,360
prefixes and score the first crossing in each trajectory. These counts
describe the supplied trajectories. Their provenance as frozen-model
outputs is unverified.

For video $i$, let $N_i$ be its frame count and
$\mathcal T_i=\{r/2:r=1,\ldots,N_i\}$ its decision times, with
$T_i=N_i/2$. The visibility label identifies the first visible sample
$b_i$ and the preceding hidden sample $a_i=b_i-0.5$ seconds. The scorer
uses $b_i$ and the color label to classify the first threshold crossing.

\paragraph{Two-code confidence.}
Let $p_{it}$ be the red probability in the prefix record at time $t$.
For the answer codes $\mathrm A$ (red) and $\mathrm B$ (blue), the
threshold rule uses
\begin{equation}
\begin{aligned}
 r_{it}(\mathrm A)&=p_{it},\qquad r_{it}(\mathrm B)=1-p_{it},\\
 h_{it}&=\max_{y\in\{\mathrm A,\mathrm B\}}r_{it}(y).
\end{aligned}
\label{eq:prelim_confidence}
\end{equation}
The two probabilities sum to one, so
$h_{it}\in[0.5,1]$. If $y_i$ is the true color code, the post-reveal
quantity in Fig.~\ref{fig:prelim_diagnostic}(a) of the main paper
is $p_{\mathrm{true},it}=r_{it}(y_i)$, which ranges from zero to one.

\paragraph{Evidence-onset strata.}
We group clips by relative onset $\rho_i=b_i/T_i$ into
\begin{equation*}
\begin{gathered}
 \lbrack0.12,0.25),\quad \lbrack0.25,0.38),\quad \lbrack0.38,0.51),\\
 \lbrack0.51,0.64),\quad \lbrack0.64,0.77),\quad \lbrack0.77,0.90).
\end{gathered}
\end{equation*}
Each interval includes its lower endpoint and excludes its upper
endpoint, and each contains 72 videos.

\subsubsection{First-Response Evaluation}
\label{app:preliminary-metrics}

The diagnostic evaluates the fixed threshold grid
\begin{equation*}
\begin{split}
 \Gamma=\{&0.60,0.65,0.70,0.75,0.80,0.85,\\
          &0.90,0.93,0.95,0.97,0.985\}.
\end{split}
\end{equation*}
For each $\gamma\in\Gamma$, the response time is
\begin{equation}
 \tau_i(\gamma)=\min\{t\in\mathcal T_i:h_{it}\geq\gamma\},
 \label{eq:prelim-first-response}
\end{equation}
with $\tau_i=\infty$ if the set is empty. The response is the
higher-probability factual code at that first crossing; ties select red.
The first response ends the trajectory. If confidence never reaches the
threshold, the video is scored as unanswered.

Within an onset stratum $\mathcal G$, let
$\mathcal A_{\mathcal G}(\gamma)=\{i\in\mathcal G:\tau_i(\gamma)\leq T_i\}$
be the answered videos and $\hat y_i(\gamma)$ the selected code.
The two plotted rates are
\begin{equation}
\begin{split}
 E_{\mathcal G}(\gamma)
  &=\frac{1}{|\mathcal G|}\sum_{i\in\mathcal A_{\mathcal G}(\gamma)}
    \mathbf1[\tau_i(\gamma)<b_i],\\
 S_{\mathcal G}(\gamma)
  &=\frac{1}{|\mathcal G|}\sum_{i\in\mathcal A_{\mathcal G}(\gamma)}
    \mathbf1[\tau_i(\gamma)\geq b_i,\;\hat y_i(\gamma)=y_i].
\end{split}
\label{eq:prelim_risk}
\end{equation}
All 72 clips in the stratum remain in both denominators.
A response before $b_i$ counts toward $E$ even if its guessed color
is correct. A correct response exactly at $b_i$ counts toward $S$.
The timely window runs from the first visible frame through the clip
endpoint.

The other outcomes are a wrong first response after visibility and
no response. The unanswered rate is
$U_{\mathcal G}=1-|\mathcal A_{\mathcal G}|/|\mathcal G|$, and the
post-reveal wrong-response rate is
$W_{\mathcal G}=1-E_{\mathcal G}-S_{\mathcal G}-U_{\mathcal G}$.
These four outcomes account for every clip.

\subsubsection{Figure Construction}
\label{app:preliminary-figure}

Panel (a) displays 32 videos per onset stratum, for 192 in total.
Within each stratum, we select 32 evenly spaced positions in video ID
order and display the resulting clips by absolute first-visible time
$b_i$, breaking ties by ID.
Each row shows one video. Orange encodes $h_{it}$
before $b_i$ on a $[0.5,1]$ scale, and teal encodes $r_{it}(y_i)$ from
$b_i$ onward on a $[0,1]$ scale. The dark line marks the reveal. Gray cells mark
times beyond $T_i$.

Panels (b,c) use all 432 videos. Each colored curve corresponds to one
relative-onset stratum, and its markers show the 11 evaluated thresholds
at their numerical positions. The connecting segments guide the eye.

\subsection{Controlled Benchmark and Evaluation}\label{supp:toc:B.2}
\label{app:controlled-evaluation}

\paragraph{Controlled benchmark and data separation.}
We use CATER's rendering infrastructure~\citep{girdhar2020cater} to
generate paired videos for a static hidden-color task.
Appendix~\ref{app:past-data} gives the reveal schedule, visibility checks,
and family splits. Each backbone filters its own training pool. Its controls
share the accepted families, except for the generator-label control, which
matches family count and reveal-index sampling without teacher selection.
Table~\ref{tab:minimal-checks} reports counts for the 3B backbone.

\paragraph{Controlled metrics and operating points.}
Appendix~\ref{app:past-calibration} defines premature responses ($E$),
timely correct responses ($S$), coverage ($C$), and failure-penalized delay
($D$, in seconds). Table~\ref{tab:controlled-main} of the main paper
averages three seeds with 1,000 test trajectories each. For a total event
count $K$, the displayed percentage is $\operatorname{round}(100K/3000,2)$.
Each response score is calibrated independently over
$\{0,0.01,\ldots,1\}\cup\{+\infty\}$. Table~\ref{tab:minimal-calibration}
compares the 1\%, 5\%, and 10\% targets on the 3B backbone.

\subsection{Supervision Controls}\label{supp:toc:B.3}
\label{app:past-controls}

\paragraph{Prefix-conditional factual targets.}
The prefix-soft control uses $[1/2,1/2,0]$ before the reveal and the factual
one-hot target afterward. It shares the three-code output interface and
all training prefixes with PAST. Its primary response score is
$\max_k r_{\theta,k}$. A separate entropy score is
$1-H(\mathbf r_\theta)/\log K$, with
$H(\mathbf r)=-\sum_k r_k\log r_k$.
Each score receives its own threshold selected from the common grid using
Eq.~\eqref{eq:past-calibration}. The paired-hard target assigns each
branch's factual answer at all training times. Its equivalence to
prefix-soft on a shared pre-reveal forward pass is given by
Eq.~\eqref{eq:past-hard-soft}.

\paragraph{Readiness supervision on a frozen factual model.}
A linear sigmoid gate is trained on the final prompt-token hidden states
of the frozen prefix-soft model. Its binary targets are the same $c_i$
used by PAST. The gate is fitted with binary cross-entropy for one pass
over the training prefixes, using the optimizer and effective batch in
Table~\ref{tab:past-config}. Its score controls response timing, and the
frozen factual model selects the answer. Calibration uses the same held-out
families and threshold grid.

\paragraph{Timing and data controls.}
The shuffled-timing control permutes the two waiting labels and two answer
labels across the four selected times within each family, applying the
same permutation to both branches. It preserves the WAIT count and uses
the branch's true answer whenever an answer label is assigned.
The post-only control uses only post-reveal prefixes, repeats each twice,
and therefore matches PAST's number of training presentations.
The generator-label control samples construction-valid training families
without teacher filtering and uses their generator labels; its family count
and reveal-index selection rule match those of PAST. The post-only model uses the maximum conditional
answer probability as its response score; controls trained with WAIT
targets use the non-wait mass. Each score is calibrated independently.

Fixed-timer and random-wait controls use the frozen prefix-soft model for
answer selection. Their response scores are $t/16$ and a uniform random
number in $[0,1]$, respectively. Random scores are generated once for each
family-time pair, shared by both branches, and held fixed across threshold
candidates. Both controls use Eq.~\eqref{eq:past-calibration} with the same
calibration families. All supervision controls preserve the causal input
protocol, family-level splits, and first-response termination rule.

\paragraph{Matched comparisons and seeds.}
Table~\ref{tab:minimal-checks} tests paired-hard and prefix-soft loss and
gradient equivalence on identical deterministic inputs and weights.
Table~\ref{tab:minimal-ablation} reports the matched 3B comparisons.

We compare PAST and prefix-soft under the same conditional confidence
rule. To isolate the response score, we also evaluate both scores on
the same PAST checkpoints. The three training
interventions use seeds 17, 29, and 43. The other 3B controls reuse the
trained checkpoints.

\subsection{Natural-Video Evaluation}\label{supp:toc:B.4}
\label{app:past-transfer}

\paragraph{Natural-video benchmarks and native metrics.}
OVO-Bench~\citep{niu2025ovo} is evaluated by its official task scorers,
with separate results for Real-Time Visual Perception, Backward Tracing,
and Forward Active Responding. We use 1,640 source questions, yielding
3,035 scored items after expanding the forward-response checkpoints.
The task denominators are OCR 149, ACR 109, ATR 116, STU 178, FPD 101,
OJR 184, EPM 297, ASI 148, HLD 186, REC 698, SSR 629, and CRR 240. The complete three-group Overall score
includes HLD and aggregates all three groups. We report CRR, SSR, and
REC separately under their task-specific scorers for clue-triggered
confirmation, sequential activity recognition, and counting.
For StreamingBench~\citep{lin2026streamingbench}, the primary visual
comparison uses the 2,500-question Real-Time Visual Understanding
(RTVU) subset, with its ten task accuracies and official aggregate.
The matched natural-video percentages in Table~\ref{tab:natural-main} of the main paper
and the local rows of Tables~\ref{tab:ovo-breakdown}
and~\ref{tab:streaming-breakdown} average three seeds on the same
evaluation items. Each task therefore has an effective count denominator
of three times its per-seed size; RTVU uses 7,500 question evaluations.
Task-group means and overall scores are computed before display rounding.

ProReady-QA~\citep{azad2026streamready} supplies annotated evidence
windows and multi-turn questions. We retain its five task groups and
report accuracy, Answer Readiness Score (ARS), and effective accuracy
$\mathrm{Acc}_e$. We use the released scorer, including its dialogue
aggregation, $\gamma_e=6$, $\gamma_\ell=1$, and shared median-duration
normalization. In that implementation,
effective accuracy multiplies the aggregate scores,
$\mathrm{Acc}_e=\mathrm{Acc}\times\mathrm{ARS}$.
We use this scorer for the matched comparisons.
The prompted-transfer evaluation contains 4,507 questions: SSR 1,342,
CRR 797, REC 843, GSD 965, and CTD 560. Overall accuracy is the
question-weighted mean; the ARS dialogue aggregation is unchanged.

\paragraph{Natural-video interfaces and information access.}
In fixed-time QA,
the trained decoder uses its full vocabulary, native prompts and answer formats,
and the official scorers.
For the ProReady-QA timing comparison, a common prompted adapter
preserves the native question and answer format
and appends ``Answer whenever you are ready; otherwise output W.''
It is queried at the prescribed query time and subsequently at 1 fps;
the first output other than W terminates the turn. These results are
labelled \emph{prompted-transfer reruns}. For the terminal-answer panel,
every method must answer at the benchmark deadline if it has not
responded. A separate abstention-allowed panel keeps unanswered turns
in the denominator, assigns zero correctness and timing credit to them,
and reports coverage. Scoring uses the first response in either protocol.
The native system panel uses the original triggers. Dialogue history
contains only causally available
questions and the model's own previous answers.

In matched QA reruns, the available stream is sampled causally at 1 fps
and the active input is capped at 32 frames. The primary Qwen2.5-VL-3B/7B
policy retains the four most recent frames and uniformly samples up to
28 historical frames from the observed prefix. Qwen2-VL-7B uses uniform
selection of up to 32 frames from the observed prefix. Each backbone
is also evaluated with only the four most recent frames, matching the
SimpleStream recency control~\citep{shen2026simplestream}. Selection uses only frames
already observed, with identical frame indices, prompts, and processing
within each PAST/control comparison. The 32-frame limit describes the
active input; historical sampling can also require an external archive.
Natural images are resized with preserved aspect ratio and padded to
$448\times448$ without cropping. Native system runs retain their
released sampling, memory, resolution, and token-pruning policies and
are labelled separately. Every clip, memory update, and retrieved item
must end at or before the current decision time.

Table~\ref{tab:matched-windows} of the main paper reports the matched
context comparison. Prefix-soft and PAST use the same families and update budget.

\subsection{External Baselines and Source Protocols}\label{supp:toc:B.5}
The recent comparison set includes StreamReady (CVPR 2026),
QueryStream (ICLR 2026), Response-G1 (ACL 2026), and DSCache
(ICML 2026)~\citep{azad2026streamready,zhang2026querystream,
ma2026responseg1,pang2026dscache}.
StreamReady is the closest trained readiness-system comparison;
QueryStream and Response-G1 provide inference-time response mechanisms;
DSCache evaluates a complementary memory-management approach.
We also compare with
VideoLLM-online~\citep{chen2024videollmonline},
Flash-VStream~\citep{zhang2025flashvstream},
Dispider~\citep{qian2025dispider}, and
TimeChat-Online~\citep{yao2025timechatonline}, which recur in the
experimental tables of these recent methods.
The Flash-VStream comparison uses the ICCV 2025 revision. QueryStream
uses the TimeChat-Online host and its training.

The controlled StreamReady row is labelled \emph{StreamReady-adapted}
because it uses the paired PAST training data. Published native references
retain their source configurations in Tables~\ref{tab:ovo-breakdown},
\ref{tab:streaming-breakdown}, and Table~\ref{tab:proready-transfer} of the main paper.
Response-G1 uses the Qwen3-VL-8B host listed in the tables.
External-system comparisons retain their defining memory and response
mechanisms. The matched supervision controls isolate the effect of the
training targets under a common update budget.

\paragraph{Source tables and protocol alignment.}
\label{app:published-provenance}
StreamReady's OVO and RTVU scores come from Table~3(a) of
\citet{azad2026streamready}; the RTVU column uses its ``Strm Real'' score.
QueryStream uses Tables~1--2 of \citet{zhang2026querystream}, with
57.2\% and 52.9\% token retention, respectively.
These rows use QueryStream with the TimeChat-Online host.
TimeChat-Online's full-token row comes from Tables~1--2 of
\citet{yao2025timechatonline}.

Response-G1 uses Tables~1--2 of \citet{ma2026responseg1}, with its native
Qwen3-VL-8B model. Its OVO evaluation samples at 1 fps, whereas its
StreamingBench implementation reduces the rate to 0.5 or 0.2 fps for
longer videos. Its graph, retrieval, and trigger computations remain
part of the native system. DSCache uses the Qwen2.5-VL-7B rows of
Tables~1--2 in \citet{pang2026dscache}. Its 32-frame cache combines four
instant and 28 cumulative frames, with a higher-resolution recent-frame
representation.

SimpleStream uses the four-frame rows of Tables~1--2 in
\citet{shen2026simplestream}. Its two-group average covers Real-Time and Backward Tracing, including
HLD.
VideoLLM-online and Dispider are common baselines in these recent papers:
their OVO entries are transcribed from Response-G1's Table~1, and their
RTVU entries from TimeChat-Online's Table~1
\citep{chen2024videollmonline,qian2025dispider,ma2026responseg1,yao2025timechatonline}.
The Flash-VStream row uses the ICCV 2025 release
\citep{zhang2025flashvstream}.

\subsection{Optimization and Statistical Uncertainty}\label{supp:toc:B.6}
\label{app:optimization-statistics}
The three student checkpoints are Qwen2.5-VL-3B-Instruct,
Qwen2.5-VL-7B-Instruct, and Qwen2-VL-7B-Instruct
\citep{bai2025qwen,wang2024qwen2vl}. These checkpoints cover two model
sizes and two versions within the Qwen family.
The teacher is a frozen copy of each student's initialization and is
used only for offline training-family filtering.
LoRA targets language-layer attention projections
(\texttt{q}, \texttt{k}, \texttt{v}, \texttt{o}) and MLP projections
(\texttt{gate}, \texttt{up}, \texttt{down}), with rank 16, scaling 32,
and zero adapter dropout. Token embeddings, output head, visual encoder,
visual merger, and original language weights remain frozen.
AdamW uses $\beta=(0.9,0.999)$, $\epsilon=10^{-8}$, weight decay 0.01,
constant learning rate $2\times10^{-5}$, and gradient norm clipping at 1.
There is no warm-up, auxiliary loss coefficient, replay, or teacher
refresh. BF16 is used for model computation and FP32 for the restricted
softmax and loss.

On the 16 H100-80GB GPUs, one prefix per device and two accumulation
steps give global batch size $16\times1\times2=32$.
With 16,000 examples, one pass therefore entails 500 optimizer updates.
Runs using fewer devices preserve the global batch size; incomplete
batches are normalized by their actual size without duplicated padding
examples. We select the final checkpoint. Data construction uses seed 0;
training seeds are 17, 29, and 43. Each tokenizer's answer-code lengths
and IDs are checked independently. Controlled preprocessing retains
every observed frame, duplicates only the final observed frame when
temporal padding is required, and disables cropping and color
augmentation. Appendix~\ref{app:past-data} gives the controlled
processor's 4,096-token bound.

\paragraph{Paired bootstrap intervals.}
The main result tables report three-seed means.
Table~\ref{tab:minimal-uncertainty} of the main paper reports 95\% paired bootstrap
intervals for the core method differences using 2,000 resamples.
Each controlled replicate samples scene families with replacement;
each natural-video replicate samples source videos and retains all
associated questions or turns. The same sampled clusters are used for
both methods and all three seeds. Each replicate recomputes the official
metric for each seed and then averages the three paired differences.
These intervals describe test-set sampling uncertainty conditional on
the three trained runs. The construction and numerical checks in
Table~\ref{tab:minimal-checks} use the reference 3B setup.

\section{Additional Experimental Results}\label{supp:toc:C}
\subsection{Preliminary Study Outcomes}\label{supp:toc:C.1}
At $\gamma=0.85$, the first threshold crossing precedes the reveal in
6 of 72 earliest-onset trajectories ($8.3\%$) and 58 of 72 latest-onset
trajectories ($80.6\%$).
At $\gamma=0.985$, the latest-onset stratum has zero premature responses,
30 timely correct responses ($41.7\%$), no post-reveal wrong responses,
and 42 unanswered clips ($58.3\%$). A higher threshold can suppress both premature
and correct crossings, so $E$ and $S$ can decrease together.

\subsection{Natural-Video Benchmark Results}\label{supp:toc:C.2}
\label{app:result-tables}

\paragraph{Reading the tables.}
Tables~\ref{tab:ovo-breakdown} and~\ref{tab:streaming-breakdown} expand
the natural-video comparison using the benchmarks' original task names.
Published rows use the source precision and native configurations.
The matched rows report three-seed means. NR indicates an unreported,
unavailable, or protocol-incompatible result.

\begin{table*}[t]
\centering
\caption{\textbf{OVO-Bench task breakdown} (\%, $\uparrow$).
PAST group means and Overall scores appear in Table~\ref{tab:natural-main} of the main paper.
Native rows retain their published configurations and sources;
PAST uses the backbone-specific input policies described in
Appendix~\ref{app:past-transfer}.
NR denotes an unreported or unavailable result.}
\label{tab:ovo-breakdown}
\begingroup
\fontsize{8.0}{9.5}\selectfont
\setlength{\tabcolsep}{2.4pt}
\renewcommand{\arraystretch}{1.16}
\begin{tabularx}{\textwidth}{@{}l*{12}{>{\centering\arraybackslash}X}@{}}
\toprule
& \multicolumn{6}{c}{Real-time perception} & \multicolumn{3}{c}{Backward tracing} & \multicolumn{3}{c}{Forward responding} \\
\cmidrule(lr){2-7}\cmidrule(lr){8-10}\cmidrule(l){11-13}
Method / model & OCR & ACR & ATR & STU & FPD & OJR & EPM & ASI & HLD & REC & SSR & CRR \\
\midrule
\multicolumn{13}{@{}l}{\textit{Published native systems}} \\
VideoLLM-online~\citep{chen2024videollmonline} & 8.1 & 23.9 & 12.1 & 14.0 & 45.5 & 21.2 & 22.2 & 18.8 & 12.2 & \textsf{NR} & \textsf{NR} & \textsf{NR} \\
Dispider~\citep{qian2025dispider} & 57.7 & 49.5 & 62.1 & 44.9 & 61.4 & 51.6 & 48.5 & 55.4 & 4.3 & 18.0 & 37.4 & 48.8 \\
TimeChat-Online~\citep{yao2025timechatonline} & 75.2 & 46.8 & 70.7 & 47.8 & 69.3 & 61.4 & 55.9 & 59.5 & 9.7 & 31.6 & 38.5 & 40.0 \\
QueryStream~\citep{zhang2026querystream} & 75.2 & 49.5 & 69.8 & 50.0 & 71.3 & 62.5 & 56.9 & 65.5 & 12.4 & 35.5 & 43.3 & 41.7 \\
Response-G1~\citep{ma2026responseg1} & 90.6 & 74.3 & 75.9 & 59.6 & 69.3 & 71.7 & 55.6 & 66.9 & 33.9 & 41.9 & 71.1 & 61.7 \\
SimpleStream~\citep{shen2026simplestream} (7B) & 94.0 & 72.5 & 80.2 & 68.0 & 76.2 & 79.3 & 54.5 & 60.8 & 40.3 & \textsf{NR} & \textsf{NR} & \textsf{NR} \\
\midrule
\multicolumn{13}{@{}l}{\textit{Matched runs: backbone-specific input policies}} \\
\rowcolor{pastrow}
\textbf{PAST} / Q2.5-3B & 88.37 & 70.64 & 78.45 & 60.30 & 70.30 & 65.76 & 88.55 & 86.71 & 59.68 & 38.73 & 55.80 & 67.36 \\
\rowcolor{pastrow}
\textbf{PAST} / Q2.5-7B & 90.16 & 71.56 & 77.30 & 61.42 & 61.06 & 67.21 & 91.47 & 88.74 & 55.38 & 51.38 & 67.73 & 70.28 \\
\rowcolor{pastrow}
\textbf{PAST} / Q2-7B & 85.68 & 71.87 & 75.00 & 63.48 & 68.65 & 65.04 & 83.28 & 86.71 & 56.45 & 44.36 & 63.12 & 70.28 \\
\bottomrule
\end{tabularx}
\endgroup
\end{table*}

\begin{table*}[t]
\centering
\caption{\textbf{StreamingBench RTVU task breakdown} (\%, $\uparrow$).
RTVU is the official aggregate over the ten visual tasks. Native rows retain published results;
PAST uses the backbone-specific input policies described in
Appendix~\ref{app:past-transfer}.
NR denotes an unreported or unavailable result.}
\label{tab:streaming-breakdown}
\begingroup
\fontsize{8.0}{9.5}\selectfont
\setlength{\tabcolsep}{2.6pt}
\renewcommand{\arraystretch}{1.16}
\begin{tabularx}{\textwidth}{@{}l*{11}{>{\centering\arraybackslash}X}@{}}
\toprule
Method / model & OP & CR & CS & ATP & EU & TR & PR & SU & ACP & CT & RTVU \\
\midrule
\multicolumn{12}{@{}l}{\textit{Published native systems}} \\
VideoLLM-online~\citep{chen2024videollmonline} & 39.07 & 40.06 & 34.49 & 31.05 & 45.96 & 32.40 & 31.48 & 34.16 & 42.49 & 27.89 & 35.99 \\
Dispider~\citep{qian2025dispider} & 74.92 & 75.53 & 74.10 & 73.08 & 74.44 & 59.92 & 76.14 & 62.91 & 62.16 & 45.80 & 67.63 \\
TimeChat-Online~\citep{yao2025timechatonline} & 80.22 & 82.03 & 79.50 & 83.33 & 76.10 & 78.50 & 78.70 & 64.63 & 69.60 & 57.98 & 75.36 \\
StreamReady~\citep{azad2026streamready} & \textsf{NR} & \textsf{NR} & \textsf{NR} & \textsf{NR} & \textsf{NR} & \textsf{NR} & \textsf{NR} & \textsf{NR} & \textsf{NR} & \textsf{NR} & 78.3 \\
QueryStream~\citep{zhang2026querystream} & 82.38 & 84.38 & 79.18 & 82.37 & 77.99 & 81.31 & 78.70 & 65.04 & 69.32 & 47.34 & 75.32 \\
Response-G1~\citep{ma2026responseg1} & 84.0 & 78.1 & 88.0 & 84.6 & 74.8 & 83.5 & 83.3 & 63.0 & 69.3 & 58.0 & 77.5 \\
DSCache~\citep{pang2026dscache} & 88.62 & 79.69 & 90.85 & 89.00 & 78.98 & 92.52 & 82.41 & 79.67 & 79.55 & 40.43 & 82.32 \\
SimpleStream~\citep{shen2026simplestream} (7B) & \textsf{NR} & \textsf{NR} & \textsf{NR} & \textsf{NR} & \textsf{NR} & \textsf{NR} & \textsf{NR} & \textsf{NR} & \textsf{NR} & \textsf{NR} & 78.47 \\
\midrule
\multicolumn{12}{@{}l}{\textit{Matched runs: backbone-specific input policies}} \\
\rowcolor{pastrow}
\textbf{PAST} / Q2.5-3B & 86.38 & 81.77 & 89.80 & 88.56 & 82.19 & 87.75 & 83.02 & 77.91 & 79.79 & 49.05 & 81.96 \\
\rowcolor{pastrow}
\textbf{PAST} / Q2.5-7B & 88.92 & 84.11 & 91.48 & 89.98 & 83.02 & 90.13 & 84.57 & 79.00 & 82.81 & 50.60 & 83.92 \\
\rowcolor{pastrow}
\textbf{PAST} / Q2-7B & 86.65 & 82.55 & 90.01 & 88.56 & 80.12 & 86.40 & 80.56 & 74.66 & 78.47 & 49.22 & 81.16 \\
\bottomrule
\end{tabularx}
\endgroup
\end{table*}

\begin{table}[t]
\centering
\caption{\textbf{ProReady-QA with abstention allowed.}
Values show the frozen model $\rightarrow$ PAST with the same prompt
on all 4,507 questions.
ARS is the Answer Readiness Score.}
\label{tab:proready-main}
\begingroup
\small
\setlength{\tabcolsep}{3.5pt}
\renewcommand{\arraystretch}{1.12}
\begin{tabular*}{\columnwidth}{@{\extracolsep{\fill}}lccc@{}}
\toprule
Backbone & Acc. (\%) & ARS & Coverage (\%) \\
\midrule
Q2.5-3B & $49.08 \to 55.25$ & $0.60 \to 0.70$ & $88.4 \to 95.1$ \\
Q2.5-7B & $54.58 \to 60.82$ & $0.63 \to 0.73$ & $91.0 \to 96.2$ \\
Q2-7B   & $53.47 \to 59.49$ & $0.62 \to 0.72$ & $89.7 \to 95.6$ \\
\bottomrule
\end{tabular*}
\endgroup
\end{table}

\paragraph{Task-level variation.}
On OVO-Bench, Qwen2.5-VL-7B with PAST scores 91.47 on EPM and
51.38 on REC (Table~\ref{tab:ovo-breakdown}). Even within forward
responding, its scores range from 51.38 on REC to 70.28 on CRR.
On StreamingBench, CT has the lowest score for all three
PAST backbones, from 49.05 to 50.60, while their RTVU aggregates range
from 81.16 to 83.92 (Table~\ref{tab:streaming-breakdown}).

\paragraph{Readiness transfer.}
Table~\ref{tab:proready-main} summarizes the abstention-allowed
comparison. Table~\ref{tab:proready-transfer} of the main paper also reports the native
StreamReady result and the terminal-answer protocol. Accuracy is in percent and ARS is
on $[0,1]$; coverage is reported for both terminal policies.
The native row preserves the accuracy and ARS in StreamReady's Table~2.
StreamReady reports an effective accuracy of 0.53 with accuracy
0.564 and ARS 0.69. The table marks effective accuracy as NR because
the published value differs from the released scorer's product of
accuracy and ARS. The matched panels score each model's first response.

\subsection{Core Mechanism Validation}\label{supp:toc:C.3}
\label{app:minimal-validation}

We evaluate evidence-aligned supervision, teacher selection, and response
scores on Qwen2.5-VL-3B. Tables~\ref{tab:minimal-ablation}
and~\ref{tab:minimal-calibration} report the mechanism controls and
calibration sensitivity. Table~\ref{tab:minimal-uncertainty} of the main paper reports paired
intervals across all three backbones, and Table~\ref{tab:minimal-checks}
reports construction checks and numerical hard/soft loss equivalence.

\begin{table*}[t]
\centering
\caption{\textbf{Mechanism controls on Qwen2.5-VL-3B.}
$E$, $S$, and $C$ are percentages; $D$ is in seconds.
Filter indicates complete-video teacher selection of the answer model's
training families. All rows use the 5\% calibration target.
Bold and underlined values mark the best and second-best result in each
metric column, including ties. Coverage is reported alongside premature
responses to distinguish silence from successful timing.}
\label{tab:minimal-ablation}
\begingroup
\fontsize{8.4}{10.2}\selectfont
\setlength{\tabcolsep}{5pt}
\renewcommand{\arraystretch}{1.18}
\begin{tabularx}{\textwidth}{@{}lcc*{4}{>{\centering\arraybackslash}X}@{}}
\toprule
Method & Filter & Response score
& $E\downarrow$ & $S\uparrow$ & $C\uparrow$ & $D\downarrow$ \\
\midrule
\multicolumn{7}{@{}l}{\textit{Reference models}} \\
Frozen init. + calibration~\citep{bai2025qwen} & N/A & $1-p_W$
& 4.53 & 74.73 & 80.97 & 1.284 \\
Prefix-soft (confidence) & Yes & $\max_k r_k$
& 1.00 & \textbf{98.93} & \textbf{100.00} & \textbf{0.105} \\
Learned gate & Yes & Sigmoid head
& 0.43 & 97.97 & 99.47 & 0.386 \\
\midrule
\multicolumn{7}{@{}l}{\textit{Training interventions; matched update budget}} \\
Post-evidence-only & Yes & $\max_k r_k$
& 2.40 & 90.27 & 96.27 & 0.923 \\
Shuffled timing & Yes & $1-p_W$
& 3.33 & 35.37 & 41.20 & 4.516 \\
Unfiltered generator-label & No & $1-p_W$
& 0.40 & 98.20 & 99.07 & 0.326 \\
\midrule
\multicolumn{7}{@{}l}{\textit{Response-score controls}} \\
Fixed-timer / Prefix-soft & Yes & $t/16$
& 4.40 & 41.13 & 47.00 & 4.820 \\
Random-wait / Prefix-soft & Yes & Fixed $\mathcal{U}[0,1]$
& \textbf{0.00} & 0.00 & 0.00 & 5.527 \\
\rowcolor{pastmainrow}
\textbf{PAST (confidence)} & Yes & $\max_k r_k$
& 1.13 & 97.47 & \underline{99.50} & 0.290 \\
\midrule
\rowcolor{pastmainrow}
\textbf{PAST (ours)} & Yes & $1-p_W$
& \underline{0.20} & \underline{98.90} & 99.10 & \underline{0.252} \\
\bottomrule
\end{tabularx}
\endgroup
\end{table*}

\begin{table*}[t]
\centering
\caption{\textbf{Calibration sensitivity on Qwen2.5-VL-3B.}
$\epsilon$ is the maximum premature-response rate allowed in calibration.
The threshold column lists seeds 17/29/43 in that order.
Scores use each method's primary response rule; all metrics are evaluated
on the same held-out test families. Bold and underlined values mark the
best and second-best result within each target, including ties.}
\label{tab:minimal-calibration}
\begingroup
\fontsize{8.4}{10.2}\selectfont
\setlength{\tabcolsep}{5pt}
\renewcommand{\arraystretch}{1.18}
\begin{tabularx}{\textwidth}{@{}clc*{4}{>{\centering\arraybackslash}X}@{}}
\toprule
$\epsilon$ & Method & $\delta^*$ (17/29/43)
& $E\downarrow$ & $S\uparrow$ & $C\uparrow$ & $D\downarrow$ \\
\midrule
1\% & Prefix-soft (confidence) & .99/.99/.99
& 0.20 & \textbf{98.77} & \textbf{99.23} & \textbf{0.156} \\
 & Learned gate & .99/.98/.99
& \underline{0.13} & 97.43 & \underline{98.87} & 0.468 \\
\rowcolor{pastmainrow}
 & \textbf{PAST (ours)} & .98/.99/.98
& \textbf{0.07} & \underline{98.30} & 98.40 & \underline{0.340} \\
\midrule
5\% & Prefix-soft (confidence) & .96/.97/.96
& 1.00 & \textbf{98.93} & \textbf{100.00} & \textbf{0.105} \\
 & Learned gate & .95/.95/.96
& \underline{0.43} & 97.97 & \underline{99.47} & 0.386 \\
\rowcolor{pastmainrow}
 & \textbf{PAST (ours)} & .94/.95/.94
& \textbf{0.20} & \underline{98.90} & 99.10 & \underline{0.252} \\
\midrule
10\% & Prefix-soft (confidence) & .96/.97/.96
& 1.00 & \underline{98.93} & \textbf{100.00} & \textbf{0.105} \\
 & Learned gate & .91/.92/.91
& \underline{0.60} & 98.03 & \underline{99.67} & 0.369 \\
\rowcolor{pastmainrow}
 & \textbf{PAST (ours)} & .90/.91/.90
& \textbf{0.40} & \textbf{98.97} & 99.60 & \underline{0.233} \\
\bottomrule
\end{tabularx}
\endgroup
\end{table*}

\begin{table*}[t]
\centering
\caption{\textbf{Construction and numerical validation for the reference 3B setup.}
Counts refer to distinct families before seed-specific training.
Teacher acceptance is $N_{\mathrm{pass}}/N_{\mathrm{valid}}$.
Construction checks cover all retained controlled splits and their
decision times. Numerical equivalence uses shared deterministic forward
passes and gradients over the same trainable parameters.}
\label{tab:minimal-checks}
\begingroup
\fontsize{8.4}{10.2}\selectfont
\setlength{\tabcolsep}{5pt}
\renewcommand{\arraystretch}{1.22}
\begin{tabularx}{\textwidth}{@{}l*{5}{>{\centering\arraybackslash}X}@{}}
\toprule
\multicolumn{6}{@{}l}{\textit{(a) Training-family selection}} \\
Teacher & Candidates & Valid & Teacher pass & Selected & Acceptance (\%) \\
\midrule
Qwen2.5-VL-3B & 10,000 & 9,592 & 8,741 & 2,000 & 91.13 \\
\bottomrule
\end{tabularx}
\par\vspace{7pt}
\begin{tabularx}{\textwidth}{@{}p{0.29\textwidth}Xcc@{}}
\toprule
\multicolumn{4}{@{}l}{\textit{(b) Construction checks}} \\
Check & Counting unit & Violations & Checked units \\
\midrule
Pre-reveal equality & Family--time pair: decoded pixels, timestamps, processor output, prompt
& 0 & 35,892 \\
Post-reveal visibility & Branch--frame: unoccluded, in bounds, target area $\geq1\%$
& 0 & 72,444 \\
Family split isolation & Family; violation means membership in multiple splits
& 0 & 3,000 \\
Causal frame access & Decision input; violation means a future frame is included
& 0 & 144,228 \\
\bottomrule
\end{tabularx}
\par\vspace{7pt}
\begin{tabularx}{\textwidth}{@{}lXc@{}}
\toprule
\multicolumn{3}{@{}l}{\textit{(c) Paired-hard / prefix-soft numerical equivalence}} \\
Quantity & Definition & Value \\
\midrule
Checked inputs & Number of identical pre-reveal paired inputs & 512 \\
Maximum loss discrepancy & $\max_i |\mathcal{L}_{i,\mathrm{hard}}-\mathcal{L}_{i,\mathrm{soft}}|$ & $2.38\times10^{-7}$ \\
Maximum gradient discrepancy & $\max_i\|g_{i,\mathrm{hard}}-g_{i,\mathrm{soft}}\|_\infty$ & $1.91\times10^{-6}$ \\
Relative gradient discrepancy & $\max_i\frac{\|g_{i,\mathrm{hard}}-g_{i,\mathrm{soft}}\|_2}{\max(\|g_{i,\mathrm{soft}}\|_2,10^{-12})}$ & $6.70\times10^{-5}$ \\
\bottomrule
\end{tabularx}
\endgroup
\end{table*}

\paragraph{Supervision and response scores.}
At the 5\% calibration target, PAST attains $S=98.90\%$,
compared with 90.27\% for post-evidence-only training and 35.37\%
for shuffled timing labels under the same update budget.
Removing teacher selection yields $E=0.40\%$, $S=98.20\%$, and
$D=0.326$\,s, compared with 0.20\%, 98.90\%, and 0.252\,s for PAST.
On the same PAST checkpoints, replacing non-WAIT mass with conditional
answer confidence raises $E$ to 1.13\% and lowers $S$ to 97.47\%.
Prefix-soft achieves a shorter delay (0.105\,s) and a slightly higher
$S$ (98.93\%). Random-wait leaves every question unanswered, giving
zero premature responses, zero coverage, and $D=5.527$\,s.

\paragraph{Calibration and paired uncertainty.}
Across the 1\%, 5\%, and 10\% targets, PAST's achieved test $E$ is
0.07\%, 0.20\%, and 0.40\%, respectively, while $S$ ranges from
98.30\% to 98.97\%.
The paired intervals for PAST's natural-video gains over frozen
initialization exclude zero for both Overall and RTVU on all three
backbones. Against prefix-soft, the controlled $E$ differences favor
PAST on all backbones. The $S$ and $D$ intervals show a
backbone-dependent trade-off (Table~\ref{tab:minimal-uncertainty} of the main paper).

The operating target constrains premature responses on the calibration
families. On the test families, the change from the 1\% to the 5\%
target raises PAST's timely correct-response rate from 98.30\% to
98.90\%, while premature responses rise from 0.07\% to 0.20\%.
Moving from 5\% to 10\% adds only 0.07 percentage points of timely
correct responses and another 0.20 points of premature responses
(Table~\ref{tab:minimal-calibration}).

\paragraph{Construction and numerical checks.}
The reference teacher passes 8,741 of 9,592 construction-valid candidate
families (91.13\%); 2,000 are selected for training.
Across the 3,000 retained families, all four construction checks record
zero violations. On 512 shared pre-reveal inputs, the maximum loss and
gradient discrepancies are $2.38\times10^{-7}$ and $1.91\times10^{-6}$,
respectively; the maximum relative gradient discrepancy is
$6.70\times10^{-5}$. These results numerically support the paired-hard /
prefix-soft identity under the shared deterministic forward pass and
the same trainable parameters.

\subsection{ProReady-QA Case Details}\label{supp:toc:C.4}
\label{app:qualitative-examples}

Figure~\ref{fig:qualitative-scenarios} of the main paper reports the
models' first answers and response indices during inference, alongside
ProReady-QA annotations~\citep{azad2026streamready} and MovieNet keyframes
from VStream-QA.

\paragraph{Case identities.}
All three cases are single-turn questions.
\begin{itemize}
\item Panel (a), SSR:
\texttt{tt1119646\_0013\_0016\_000214}.
The question is issued at index 269. The evidence window is $[540,629]$,
and the reference answer is ``Light blue shirt.''
\item Panel (b), GSD:
\texttt{tt0086250\_0006\_0010\_000214}.
The question is issued at index 269. The evidence window is $[360,449]$,
and the reference answer is ``Yes.''
\item Panel (c), SSR:
\texttt{tt1119646\_0013\_0016\_000312}.
The question is issued at index 449. The evidence window is $[540,629]$,
and the reference answer is ``laughing and interacting.''
\end{itemize}

\paragraph{Source frames.}
The annotation JSON, clip boundaries, and frame manifest are available
from the
\href{https://huggingface.co/datasets/shehreen3764/ProReady-QA}{ProReady-QA release}.
The selected JPEGs were retrieved from
\href{https://huggingface.co/datasets/IVGSZ/VStream-QA/tree/main/vstream-realtime}{the VStream-QA MovieNet archive}.
The two selected clips span shots 678--1131 and 539--827, respectively.
The filmstrips show selected frames from those clips at their original
aspect ratios.

\paragraph{First responses.}
In panel (a), the frozen baseline answers ``Dark shirt'' at index 400,
and PAST answers ``Light blue shirt'' at 570. In panel (b), both models
answer ``Yes'' at indices 300 and 432, respectively. In panel (c), both
answer ``Laughing'' at indices 629 and 650, respectively. The dashed
lines show the waiting interval from question onset to the first answer.

The answers agree in (b) and (c), but their timing differs. In (b), the
baseline answers 60 indices before the window opens and PAST answers
72 indices after it opens. In (c), the baseline answers at the window
endpoint and PAST answers 21 indices later.

The ProReady-QA and VStream-QA releases specify non-commercial research
use. The underlying MovieNet source terms also apply.

\onecolumn
\subsection{Additional First-Response Trajectories}\label{supp:toc:C.5}
\label{app:additional-first-responses}

\begin{figure}[H]
\centering
\kern-2.972bp
\includegraphics[width=\textwidth]{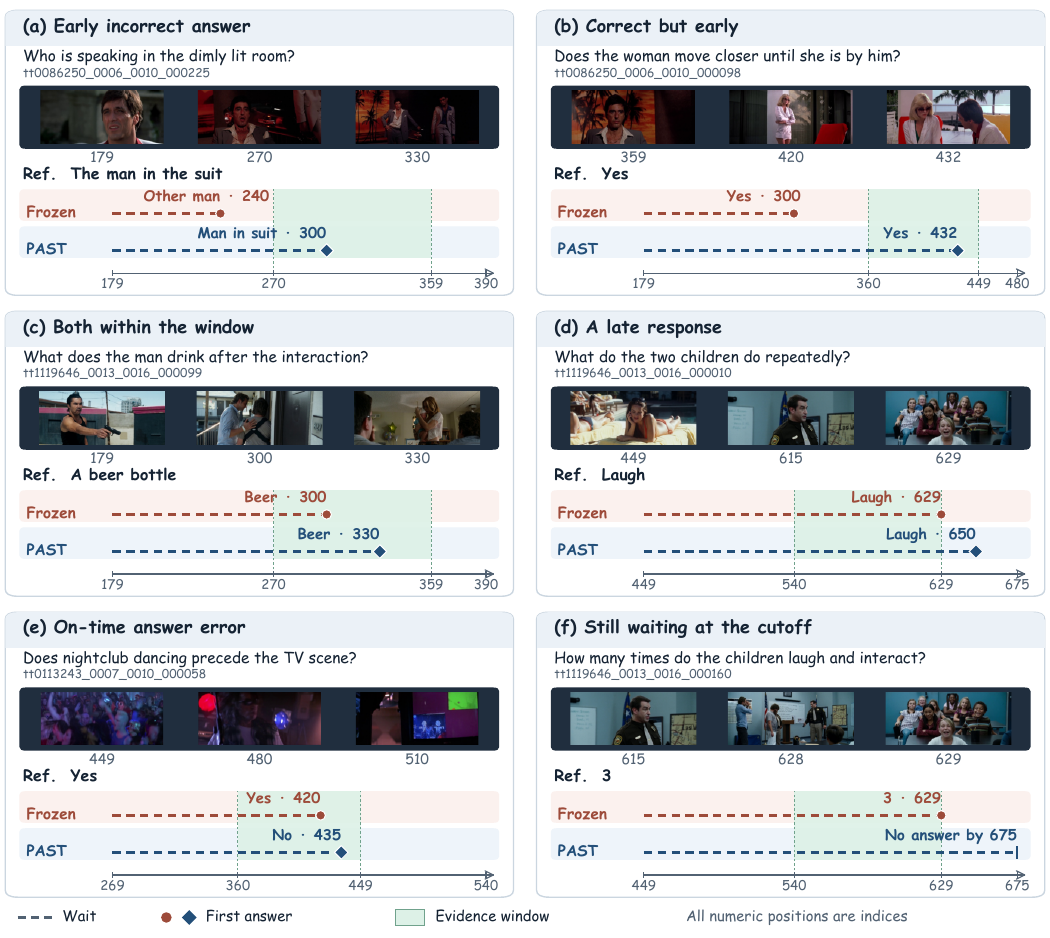}
\caption{\textbf{Additional first-response timing results on ProReady-QA.}
Each card gives its benchmark question ID, an abridged question, selected
source frames, and the reference answer. Green regions are annotated
evidence windows; circles and diamonds mark the first answers from the
frozen baseline and PAST, respectively. Dashed lines show waiting from
question onset to the first answer or the displayed cutoff. All numeric
positions are source indices. In (f), PAST produces no answer through
index 675; the plot does not show its behavior beyond this cutoff.}
\label{fig:additional-first-responses}
\kern6.934bp
\end{figure}

Figure~\ref{fig:additional-first-responses} presents six additional
first-response trajectories from model inference on ProReady-QA,
using benchmark annotations~\citep{azad2026streamready} and frame sources
as in Appendix~\ref{app:qualitative-examples}.
The examples show early answers, responses within the evidence window,
late responses, answer errors, and waiting through the displayed cutoff.

\paragraph{Timing and answer errors.}
In panel (c), both models identify the drink as beer within the annotated
window despite answering 30 indices apart. Panel (e) shows why timing
and correctness are scored separately. Both responses fall inside the
window, but only the frozen model answers the question correctly.
In panel (f), the frozen model gives the
reference count at index 629, while PAST is still waiting at the last
displayed index, 675.

\twocolumn
\section{Proofs of Target Properties}\label{supp:toc:D}
\label{app:past-algebra}
\subsection{Preservation of Probability Mass}\label{supp:toc:D.1}
Equation~\mainequation{eq:past-target} in the main paper has the equivalent linear form
$\mathbf z=R(c)\mathbf u$, where
$R(c)=[cI_K;(1-c)\mathbf1_K^{\top}]\in\mathbb R^{(K+1)\times K}$.
Each column is nonnegative and sums to one. For $c=0$, all columns equal
the \pastwait{} basis vector; for $c=1$, the first $K$ coordinates preserve
$\mathbf u$. The implementation forms $[c\mathbf u;1-c]$ directly.

\begingroup
\makeatletter
\patchcmd{\subsection}{-8pt}{-6.55159pt}{}{\PackageError{past}{Proof subsection spacing patch failed}{}}
\makeatother
\subsection{Loss Decomposition}\label{supp:toc:D.2}
For finite logits, $0<s_\theta<1$ and
$p_{\theta,k}=s_\theta r_{\theta,k}$ for $k\leq K$.
Substituting into the single-example loss gives
$\mathcal L_i=-c_i\log s_\theta-(1-c_i)\log(1-s_\theta)
-c_i\mathbf u_i^{\top}\log\mathbf r_\theta$,
which establishes Eq.~\mainequation{eq:past-factorization} in the main paper.
The logit gradient is
$\nabla_{\boldsymbol\ell_\theta}\mathcal L_i=\mathbf p_\theta-\mathbf z_i$.
At $c_i=0$, the loss has no conditional-answer cross-entropy term, although
updates to the shared decoder can change its factual predictions.

\subsection{Paired-Hard and Prefix-Soft Equivalence}\label{supp:toc:D.3}
For an identical pre-reveal input, let $\mathbf u_0,\mathbf u_1$ be the two
factual one-hot targets and let $\bar{\mathbf u}=(\mathbf u_0+\mathbf u_1)/2$.
For a shared prediction $\mathbf p$ with positive coordinates,
\begingroup
\addtolength{\abovedisplayskip}{-3.607bp}
\addtolength{\belowdisplayskip}{-3.607bp}
\begin{equation}
 \frac12\sum_{j=0}^1\pastCE([\mathbf u_j;0],\mathbf p)
 =\pastCE([\bar{\mathbf u};0],\mathbf p).
 \label{eq:past-hard-soft}
\end{equation}
\endgroup
This follows from linearity in the target. The gradients also agree when
both objectives use the same forward pass and weights. Under the balanced
two-color construction, $\bar{\mathbf u}=(1/2,1/2)$ is the pre-reveal factual
distribution. Paired hard labels thus provide the same uncertainty target as the soft
labels before the reveal. PAST gives both branches the same explicit
waiting target, which we compare with factual supervision in the
matched training runs.

\endgroup

\end{document}